\documentclass[10pt,twocolumn,letterpaper]{article}

\usepackage[pagenumbers]{cvpr}

\usepackage{booktabs}
\usepackage{multirow}
\usepackage{graphicx}
\usepackage{colortbl}
\usepackage{anyfontsize}
\usepackage{dblfloatfix}
\usepackage{placeins}
\providecommand{\best}[1]{\textbf{#1}}
\providecommand{\second}[1]{\underline{#1}}

\definecolor{cvprblue}{rgb}{0.21,0.49,0.74}
\usepackage[pagebackref,breaklinks,colorlinks,allcolors=cvprblue]{hyperref}
\DeclareRobustCommand{\rhoB}{\mathord{\scalebox{1.2}{$\rho$}}}
\newcommand{\rhoS}[1]{\rhoB_{\,\text{#1}}}

\def\confName{CVPR}
\def\confYear{2027}

\title{SHARP: A Self-Improving Hyperspectral Agent for Restoration and Planning}

\author{
Zhehui Wu$^{1}$ \quad Yong Chen$^{2}$ \quad He Huang$^{3}$ \quad Yu Sheng$^{3}$ \quad Wei He$^{3,4\dagger}$ \quad Naoto Yokoya$^{1,4\dagger}$\\[4pt]
{\normalsize $^{1}$The University of Tokyo \quad $^{2}$Jiangxi Normal University \quad $^{3}$Wuhan University}\\
{\normalsize $^{4}$RIKEN Center for Advanced Intelligence Project}\\[4pt]
{\tt\small zhehuiwu@g.ecc.u-tokyo.ac.jp, chen\_yong@jxnu.edu.cn, huang\_he@whu.edu.cn,}\\
{\tt\small shengyu@whu.edu.cn, weihe1990@whu.edu.cn, yokoya@k.u-tokyo.ac.jp}\\[4pt]
{\small $^{\dagger}$Corresponding authors}
}

\begin{document}
\maketitle
\begin{abstract}
Hyperspectral images (HSIs) often suffer from diverse composite degradations during acquisition, which challenge restoration methods with fixed capabilities. Cascaded task-specific models accumulate errors, while all-in-one models suffer from interference among degradations in shared parameters. In this work, we propose SHARP, a self-improving HSI restoration agent that grows by filling its measured capability gaps. By evaluating the spatial and spectral quality of its restoration tools, SHARP locates coverage gaps where its tools perform worst and decision gaps where it overlooks suitable tools. For coverage gaps, a coding agent constructs base tools, spatial–spectral coordinators that fuse tool outputs across locations and bands, and adapters that make tool chains compatible. SHARP records new tools once they pass staged admission. To use these tools under user requirements such as spectral fidelity and efficiency, we build a shared decision model that performs pre-execution planning and post-execution assessment without clean references. The model is retrained when selection regret reveals a decision gap. Experiments on natural and remote sensing HSIs show that SHARP outperforms state-of-the-art all-in-one models and restoration agents, while demonstrating generalization and real-world applicability. Code is available at \url{https://github.com/ZhehuiWu/SHARP}.
\end{abstract}

\section{Introduction}
\label{sec:intro}

Hyperspectral images (HSIs) capture spatial and spectral information across contiguous bands, supporting land-cover classification~\cite{hong2022spectralformer,li2024mambahsi}, environmental monitoring~\cite{pei2023methane}, and material characterization~\cite{salas2025materials}. However, degradations such as noise~\cite{lai2023hsdt,fu2024ssumamba}, haze~\cite{wu2025mphsir}, missing data~\cite{truong2024agtc,xu2025hnn}, and blur~\cite{chang2021olrt,geng2025evhdnet} can coexist during acquisition and compromise spatial detail and spectral fidelity, making restoration under composite degradations essential for HSI applications.

To address these degradations, researchers have made substantial progress in HSI restoration tasks such as denoising~\cite{lai2023hsdt,fu2024ssumamba}, missing data completion~\cite{truong2024agtc,xu2025hnn}, and spatial super-resolution~\cite{zhang2023essaformer,chen2025hsrmamba}. However, models designed for a specific degradation struggle with composite degradations, and simply cascading them can cause errors to accumulate from unsuitable ordering or model incompatibility~\cite{chen2024restoreagent,zhu2025agenticir}. Following advances in all-in-one image restoration~\cite{li2022airnet,potlapalli2023promptir,conde2024instructir,guo2024onerestore,li2025foundir}, HSI studies have adopted unified models to handle multiple degradation types~\cite{wu2025mphsir,wang2026damp,shan2026fcdphsir} and composite degradations~\cite{cheng2026prompthsi}. Nevertheless, these approaches face task interference and a trade-off between generality and performance~\cite{chen2024restoreagent,li2025foundir,jiang2025aiosurvey}. Moreover, their fixed architectures constrain capability expansion and adaptation to diverse inputs and restoration requirements.

These limitations have motivated research on agent-based image restoration. Such methods use specialist models as tools and leverage large language and vision-language models to analyze degradations, select tools, and determine execution order~\cite{chen2024restoreagent,zhu2025agenticir}. Some approaches also assess intermediate outputs and use reflection, rollback, and replanning to correct unsuitable operations~\cite{zuo2025fourkagent,jiang2026mair}. Others learn tool-selection policies from quality feedback to reduce redundant calls~\cite{lu2026restorer1,zhang2026tiragent}. This modular design combines the strengths of specialist models and accommodates new tools, enabling restoration adapted to different inputs.

\begin{figure*}[t]
    \centering
    \includegraphics[width=1.0\textwidth]{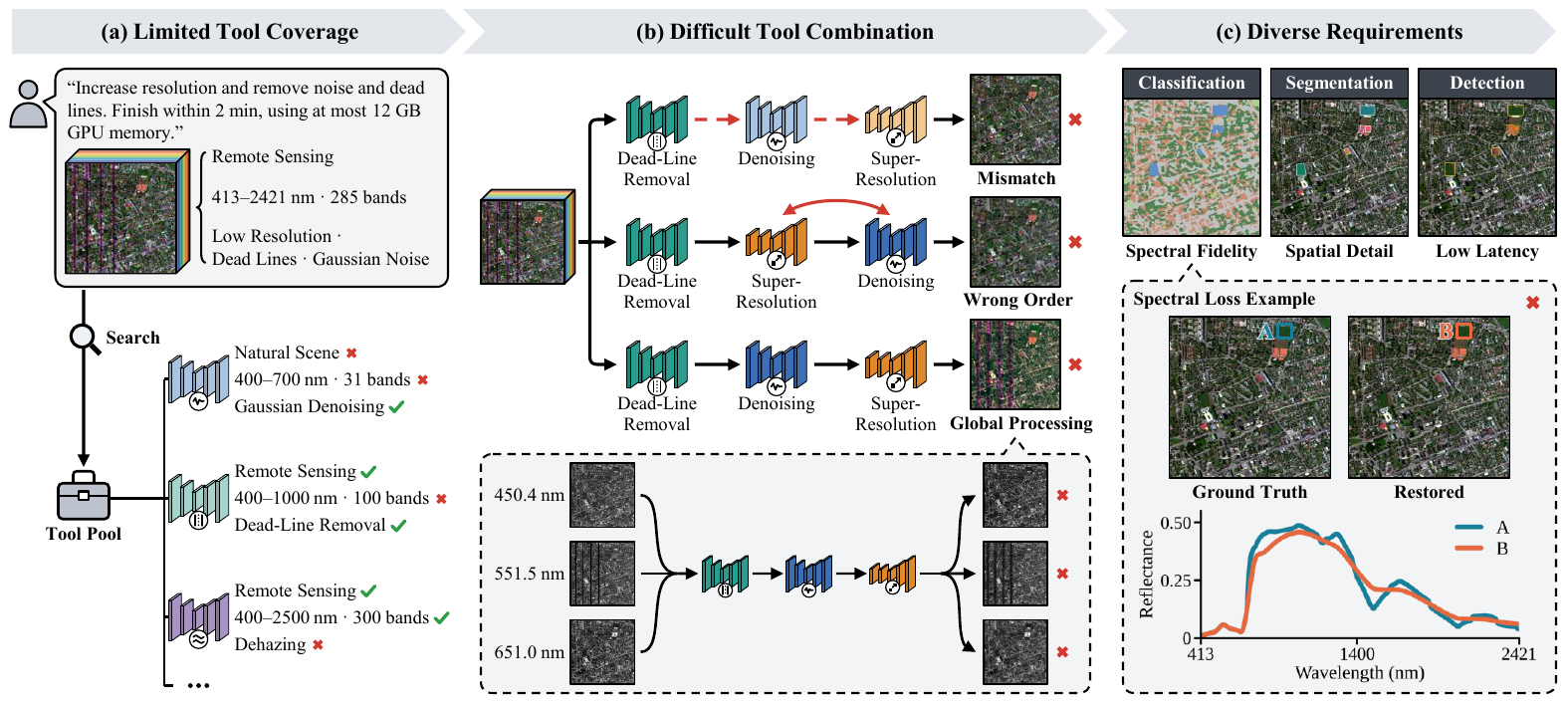} 
    \vskip -10pt
    \caption{Challenges in agent-based HSI restoration: (a) limited tool coverage across degradations, scenes, and spectral configurations; (b) difficult tool combination due to compatibility, ordering, and local degradation constraints; and (c) task-dependent requirements for spatial quality, spectral fidelity, and efficiency.}
    \vskip -10pt
    \label{fig:1}
\end{figure*}

However, to the best of our knowledge, HSI restoration still lacks a dedicated agentic framework, with three key challenges hindering the adaptation of existing approaches. \textbf{1) Limited tool coverage.} HSI tools must accommodate different degradations, scenes, and spectral configurations, yet cross-sensor differences in band counts and wavelength sampling make tool reuse difficult~\cite{ji2026specaware}. As shown in Fig.~\ref{fig:1}(a), existing tools fail to simultaneously match the input degradation, scene, and spectral configuration. \textbf{2) Difficult tool combination.} As illustrated in Fig.~\ref{fig:1}(b), a mismatch between one tool's output and the next tool's expected input, or an incorrect execution order, degrades restoration quality~\cite{lin2025jarvisir}. Moreover, applying the same tool chain globally across all regions and bands can leave residual degradation while damaging clean information~\cite{xiao2024ras2s}. In the illustrated bands, global processing leaves residual noise at 450.4 nm, spreads localized dead-line artifacts at 551.5 nm, and removes fine details from the clean 651.0 nm band. \textbf{3) Diverse requirements.} Different downstream tasks impose different requirements on restoration. As illustrated in Fig.~\ref{fig:1}(c), classification requires spectral fidelity~\cite{platt2026crism}, segmentation relies on spatial detail~\cite{yun2024spectr}, and timely detection demands limited runtime~\cite{zhao2024rtdetr}. In the lower example, the restored image looks similar but loses key spectral peaks and troughs needed for classification.

To address these challenges, we propose SHARP, a \textbf{S}elf-improving \textbf{H}yperspectral \textbf{A}gent for \textbf{R}estoration and \textbf{P}lanning. Unlike existing restoration agents that rely on a fixed toolset, SHARP measures tool capability in both spatial and spectral quality, locates coverage gaps and decision gaps, and fills coverage gaps with base and combination tools built by a coding agent from design priors. The combination tools include a local spatial--spectral coordinator for fusing complementary results across locations and bands and a serial adapter for resolving incompatibility in tool chains. New tools pass staged admission and are stored as tool records with their value and cost. During restoration, SHARP filters candidate tools by the user request and metadata. A shared decision model then predicts the quality change and risk of each candidate before execution to select tools step by step, and assesses the actual result after execution to roll back harmful steps. When a decision gap arises, SHARP retrains the shared decision model. Our main contributions are summarized as follows:
\begin{itemize}
    \item We propose SHARP, a self-improving hyperspectral restoration agent that locates coverage and decision gaps through capability measurement and fills them with newly built tools and a retrainable shared decision model, respectively. SHARP outperforms state-of-the-art methods on natural and remote sensing HSIs and generalizes well to unseen sensors, degradations, and real-world data.
    \item We combine base tools through a local spatial--spectral coordinator that adaptively fuses tool outputs across regions and bands, and a serial adapter that resolves incompatibility in tool chains.
    \item We develop a shared decision model that tailors restoration to user requirements, predicting the quality changes and risk of candidate tools before execution and assessing their results afterward without clean references.
\end{itemize}

\section{Related Work}
\subsection{Hyperspectral Image Restoration}

HSI restoration aims to recover spatial structures and spectral information through tasks such as denoising~\cite{lai2023hsdt,fu2024ssumamba}, destriping~\cite{pan2023sldr,li2024lrtdahl}, inpainting~\cite{truong2024agtc,xu2025hnn}, deblurring~\cite{chang2021olrt,geng2025evhdnet}, and spatial super-resolution~\cite{zhang2023essaformer,chen2025hsrmamba}. Traditional methods incorporate non-local self-similarity~\cite{he2022ngmeet,ye2023bayesian}, low-rank~\cite{chang2021olrt,xu2025hnn}, sparsity~\cite{chen2020lrtdgs,li2024lrtdahl}, and total variation~\cite{wang2023tctv,chen2023tptv} priors into iterative optimization, but depend on handcrafted assumptions and are computationally expensive. Deep learning methods use convolutional neural networks (CNNs)~\cite{yuan2019hsid,jiang2020sspsr,zhuang2024eigencnn}, transformers~\cite{li2023sert,lai2023hsdt,zhang2023essaformer}, and Mamba~\cite{fu2024ssumamba,chen2025hsrmamba} to learn spatial--spectral representations and improve restoration quality. However, these methods remain task-specific.

To address diverse degradations, research has shifted toward unified HSI restoration~\cite{jiang2025aiosurvey}. DDS2M~\cite{miao2023dds2m}, HIR-Diff~\cite{pang2024hirdiff}, and LatentHSI~\cite{cao2025latenthsi} use diffusion priors for multiple tasks but rely on slow iterative sampling. Among all-in-one models, MP-HSIR~\cite{wu2025mphsir} combines low-rank spectral prompts with text-visual prompts to enhance spectral reconstruction and degradation perception. PromptHSI~\cite{cheng2026prompthsi} uses vision and language cues to guide frequency modulation and disentangle composite degradations. FCDP-HSIR~\cite{shan2026fcdphsir} generates prompts adapted to degradation intensity from spatial and frequency features. DAMP~\cite{wang2026damp} uses degradation metrics to guide expert selection and fusion. 

\subsection{Multi-Degradation Image Restoration}

Existing methods for multiple degradations mainly fall into all-in-one and agent-based approaches.

\noindent\textbf{All-in-One.} Early RGB methods encode degradations via contrastive learning in AirNet~\cite{li2022airnet} or prompts in PromptIR~\cite{potlapalli2023promptir}. InstructIR~\cite{conde2024instructir} and OneRestore~\cite{guo2024onerestore} further condition restoration on user instructions and scene descriptions, respectively. To handle multiple unknown degradations, AutoDIR~\cite{jiang2024autodir} iteratively guides diffusion restoration with degradation analysis. To balance generality and performance, FoundIR~\cite{li2025foundir} combines generalist and specialist models, while RAR~\cite{chen2026rar} integrates restoration and quality verification in a shared latent space. Yet fixed models suffer from task interference and limited expandability.

\noindent\textbf{Agent-Based.} Agents instead treat tool selection as a sequential decision process~\cite{yang2026airsurvey}. RestoreAgent~\cite{chen2024restoreagent} first uses multimodal large language models (MLLMs) to analyze degradations, select and order tools. To correct errors, AgenticIR~\cite{zhu2025agenticir} adds reflection and replanning, and 4KAgent~\cite{zuo2025fourkagent} selects the best of multiple tool outputs at each step via quality assessment. To avoid exhaustive tool use, TIR-Agent~\cite{zhang2026tiragent} trains a tool-calling policy via supervised fine-tuning and reinforcement learning, and other studies learn policies from MLLM perceptual feedback~\cite{lu2026restorer1} or jointly optimize planning and tool training~\cite{zhu2026opera}. Recent work further fuses experts dynamically~\cite{xiong2026beyondsequential}, evolves from experience~\cite{zhuang2026evoiragent,shao2026skillir}, and predicts and verifies action outcomes~\cite{zhang2026preactir}, even in remote sensing~\cite{qi2026eorestore}. However, agents remain bounded by tool coverage and compatibility.

Both limitations worsen for HSIs. Domain and spectral mismatches hinder tool reuse, while local spatial--spectral variation and difficult quality assessment complicate planning, leaving HSI restoration agents underexplored.

\section{Method}
\label{sec:method}

\begin{figure*}[t]
    \centering
    \includegraphics[width=1.0\textwidth]{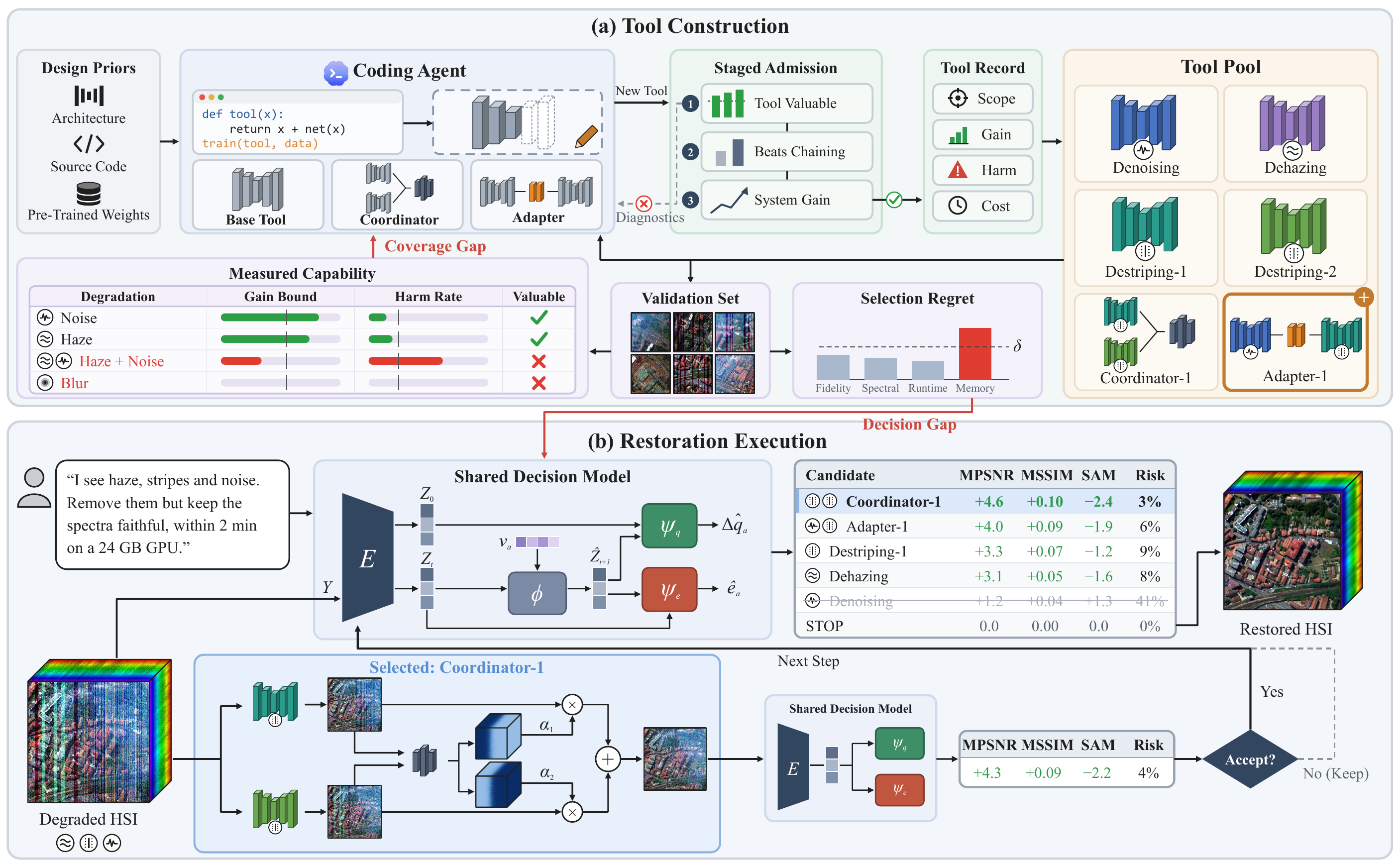} 
    \vskip -10pt
    \caption{Overview of SHARP. (a) Tool construction: guided by coverage and decision gaps, the coding agent builds base and combination tools from design priors, and each tool enters the tool pool after staged admission checks. (b) Restoration execution: the shared decision model predicts each candidate's gain and risk before execution and assesses the result after execution.}
    \vskip -10pt
    \label{fig:2}
\end{figure*}

\subsection{Problem Formulation and Overview}
\label{sec:formulation}

Let $X\in\mathbb{R}^{B\times H\times W}$ be a clean HSI with $B$ bands, height $H$, and width $W$. Under $N$ sequential degradations $\mathcal{D}_1,\ldots,\mathcal{D}_N$ such as noise, stripes, and blur, the observed image $Y\in\mathbb{R}^{B\times H\times W}$ is
\begin{equation}
  Y=\mathcal{D}_N\Big(\cdots\mathcal{D}_2\big(\mathcal{D}_1(X)\big)\Big).
  \label{eq:1}
\end{equation}

To handle such composite degradations, SHARP restores $Y$ by invoking tools from a tool pool $\mathcal{K}$ step by step. Starting from $\hat{X}_0=Y$, at each step $t$ it selects a tool $a$ according to the current result $\hat{X}_t$ and obtains $\hat{X}_{t+1}=f_a(\hat{X}_t)$, where $f_a$ is the restoration network of $a$. Once SHARP stops, the current result becomes the final output $\hat{X}$. As each tool is reliable only within its training coverage, SHARP uses optional metadata $\mathcal{M}$, such as band center wavelengths $\boldsymbol{\lambda}\in\mathbb{R}^{B}$, validity masks, and the sensor type, to exclude inapplicable tools, with missing entries marked as unknown. A text request $U$ may further specify the target degradations, quality priorities, and resource limits. An LLM parses $U$ once into these fields, which give the restoration target, a predefined utility function $u_U$, and a resource budget $\beta_U$, with a fidelity-first setting and all degradations as the target when $U$ is absent. The restoration objective is
\begin{equation}
  \max\ u_U\big(q(\hat{X})-q(Y)\big)
  \quad\text{s.t.}\quad c(\hat{X})\le\beta_U,
  \label{eq:2}
\end{equation}
where the maximum is over tool sequences and $c(\hat{X})$ is the total runtime and peak memory. The quality vector $q(\cdot)$ is computed against $X$ and consists of mean peak signal-to-noise ratio (MPSNR), mean structural similarity (MSSIM), and negated spectral angle mapper (SAM). Solving Eq.~\eqref{eq:2} is limited by an inadequate tool pool, and $q$ cannot be computed during restoration since $X$ is unavailable. As shown in Fig.~\ref{fig:2}, SHARP therefore expands its tool pool from measured capability gaps and uses a shared decision model to predict and assess tool outcomes without $X$.

\subsection{Gap-Driven Tool Construction}
\label{sec:construction}

Existing restoration agents plan over a fixed toolset~\cite{chen2024restoreagent,zhu2025agenticir}, and planning cannot compensate when the input exceeds the toolset's capability. As shown in Fig.~\ref{fig:2}(a), SHARP expands its tool pool in a closed loop driven by measured results.

\noindent\textbf{Capability Measurement.}
On a held-out validation set $\mathcal{V}$ whose degradation sequences all appear in the training set, we build a single-degradation setting for each degradation and a composite-degradation setting for each combination, covering diverse scenes and parameters. A new tool $a$ is compared with the best existing tool $\bar{a}$ of the same target within the same budget $\beta_U$, or $\bar{a}$ is no processing if none exists. The average gain of $a$ over $\bar{a}$ is
\begin{equation}
  g_a=\frac{1}{|\mathcal{V}|}\sum_{(X,Y)\in\mathcal{V}}\Big[q\big(f_a(Y)\big)-q\big(f_{\bar{a}}(Y)\big)\Big],
  \label{eq:3}
\end{equation}
where the sum runs over the samples $(X,Y)$ of the setting corresponding to the target of $a$. To exclude chance gains from a few scenes, we estimate the lower confidence bound $l_a$ of $g_a$ by paired scene-level bootstrap~\cite{efron1993bootstrap}. However, a tool with a positive average gain may still severely damage individual samples, which is unacceptable in practical restoration. We therefore define the severe-harm rate $h_a$ as the fraction of samples on which any metric drops by more than a threshold $\theta$ relative to the input. We call $a$ valuable if $l_a$ improves some metric by at least a threshold $\epsilon$ without lowering any metric by more than a threshold $\xi$, and $h_a$ does not exceed a threshold $\eta$.

\noindent\textbf{Gap Localization and Tool Construction.}
Capability gaps are of two types. The first is the coverage gap, located by capability measurement at the chain level. Within a budget $\beta_U$, coverage gaps $\mathcal{G}$ are the degradations and degradation combinations ranked by the relative utility of their best tool chains, with the lowest ranked first. The relative utility is the fraction of the difference between the input and the clean HSI that the tool chain recovers on each metric, weighted by $u_U$. Unlike LLM tool makers that write code functions~\cite{cai2024latm,qian2023creator,wang2024voyager}, a coding agent $\Pi$ builds trainable restoration networks for the coverage gaps $\mathcal{G}$:
\begin{equation}
  f'=\Pi\big(\mathcal{G},\,\mathcal{K},\,\mathcal{P},\,\mathcal{F}\big),
  \label{eq:4}
\end{equation}
where $\mathcal{P}$ denotes design priors such as the architectures, source code, and pre-trained weights of existing HSI restoration models, and $\mathcal{F}$ is feedback from failed attempts. Starting from an empty pool, $\Pi$ decides which gap to target and how to build each tool. Single-degradation gaps are filled by base tools, and composite-degradation gaps by combination tools built on parent tools, as detailed in Sec.~\ref{sec:coordination}. Construction continues until $\Pi$ stops or the compute budget is exhausted.

The second is the decision gap, where the decision model misses a suitable tool in the pool. We measure it by the selection regret
\begin{equation}
  R_U=\frac{1}{|\mathcal{S}|}\sum_{s\in\mathcal{S}}\Big[u_U\big(\Delta q_{a^{*}}(s)\big)-u_U\big(\Delta q_{\hat{a}}(s)\big)\Big],
  \label{eq:5}
\end{equation}
where $\mathcal{S}$ contains the images $s$ that SHARP takes as input at each step when restoring $\mathcal{V}$, and $\Delta q_a(s)=q(f_a(s))-q(s)$ is the measured quality change. Among the candidates filtered by $U$, $\mathcal{M}$, and the tool records, $a^{*}$ has the highest measured utility and $\hat{a}$ is chosen by the decision model. If $R_U$ exceeds a threshold $\delta$ under any preference type, the decision model is retrained as in Sec.~\ref{sec:decision}.

\noindent\textbf{Staged Admission and Tool Records.}
As shown in Fig.~\ref{fig:2}(a), a new tool must pass three stages in order. Stage 1 requires it to be valuable. Stage 2 further requires a combination tool to beat the best sequential execution of its parents. Stage 3 requires the full system with the retrained decision model to improve some metric without degrading any metric or raising the severe-harm rate. Each admitted tool is stored as a tool record
\begin{equation}
  \rho_a=\big(\Omega_a,\ l_a,\ h_a,\ c_a\big),
  \label{eq:6}
\end{equation}
where $\Omega_a$ is the applicability scope, covering the target degradation and the verified spectral and spatial configurations; $l_a$ and $h_a$ come from capability measurements; and $c_a$ is the measured runtime and peak memory. A tool is archived once another tool of the same target can fully replace it without degrading SHARP on the validation set.

\subsection{Coordinator and Adapter}
\label{sec:coordination}

Combining tools faces two problems. A single tool chain over the whole image ignores degradation differences across regions and bands~\cite{yu2022pathrestore,xiao2024ras2s}, and chained tools accumulate errors when one output does not suit the next~\cite{lin2025jarvisir,zhu2026opera}. We address them with coordinators and adapters, respectively, both built by the coding agent via Eq.~\eqref{eq:4}.

\noindent\textbf{Local Spatial--Spectral Coordinator.}
For a composite-degradation gap, if the parent tools relevant to the combination show clear advantages in different regions or bands on the validation set, the coding agent builds a coordinator. As shown in Fig.~\ref{fig:2}(b), its typical form weights the parent outputs at each location and band as
\begin{equation}
  \begin{aligned}
    \hat{X}_{t+1}&=\sum_{k=1}^{K}\alpha_k\odot O_k,\\
    \boldsymbol{\alpha}&=\mathrm{softmax}\big(\mathcal{C}(\hat{X}_t,\boldsymbol{O},\mathcal{M})\big),
  \end{aligned}
  \label{eq:7}
\end{equation}
where $O_k=f_k(\hat{X}_t)$ is the output of the $k$-th of $K$ parent tools, $\boldsymbol{O}=(O_1,\ldots,O_K)$, $\mathcal{C}$ is the coordination network, $\odot$ is the Hadamard product, and the weights $\boldsymbol{\alpha}=(\alpha_1,\ldots,\alpha_K)$ with $\alpha_k\in[0,1]^{B\times H\times W}$ are normalized by softmax over the tools at each element. Unlike a single chain over the whole image, the coordinator exploits the complementary strengths of the parent tools and keeps each tool away from regions and bands where it performs poorly.

\noindent\textbf{Serial Adapter.}
If admitted tools $a$ and $b$ perform poorly when chained under the composite-degradation setting, indicating incompatibility or error accumulation, the coding agent builds an adapter $\mathcal{A}$ that adjusts the input, intermediate result, or output of the chain, such as $f_b\big(\mathcal{A}(f_a(\hat{X}_t))\big)$ for the intermediate result. 

\begin{table*}[t]
\centering
\caption{Quantitative comparison on the natural scene and remote sensing test sets. $^{*}$ denotes RGB restoration agents equipped with HSI tools. The best and second-best results are in \textbf{bold} and \underline{underlined}. Time is the average runtime per image.}
\vspace{-4pt}
\label{table1}
\footnotesize
\def\tabhd#1{\makebox[3.5em][c]{\fontsize{6.5}{7}\selectfont #1}}
\setlength{\tabcolsep}{1.5pt}
\renewcommand{\arraystretch}{1.2}
\setlength{\aboverulesep}{0pt}
\setlength{\belowrulesep}{0pt}
\resizebox{\linewidth}{!}{%
\begin{tabular}{>{\hspace{3.5pt}}c<{\hspace{3.5pt}} | >{\hspace{3.5pt}}c<{\hspace{3.5pt}} | ccc ccc | ccc ccc | c}
\toprule
\multirow{3}{*}{Type} & \multirow{3}{*}{Method}
 & \multicolumn{6}{c|}{Natural Scene}
 & \multicolumn{6}{c|}{Remote Sensing}
 & \multirow{3}{*}{\hspace{3pt}Time (s)$\downarrow$\hspace{3pt}} \\
\cmidrule(lr){3-8} \cmidrule(lr){9-14}
 &
 & A & B & C & \multicolumn{3}{c|}{Overall}
 & A & B & C & \multicolumn{3}{c|}{Overall}
 & \\
\cmidrule(lr){3-5} \cmidrule(lr){6-8} \cmidrule(lr){9-11} \cmidrule(lr){12-14}
 &
 & \tabhd{MPSNR$\uparrow$} & \tabhd{MPSNR$\uparrow$} & \tabhd{MPSNR$\uparrow$} & \tabhd{MPSNR$\uparrow$} & \tabhd{MSSIM$\uparrow$} & \tabhd{SAM$\downarrow$}
 & \tabhd{MPSNR$\uparrow$} & \tabhd{MPSNR$\uparrow$} & \tabhd{MPSNR$\uparrow$} & \tabhd{MPSNR$\uparrow$} & \tabhd{MSSIM$\uparrow$} & \tabhd{SAM$\downarrow$}
 & \\
\midrule
\multirow{5}{*}{All-in-one}
 & Restormer~\cite{zamir2022restormer}
 & 39.37 & 40.05 & 39.44 & 39.62 & 0.947 & 4.91
 & 32.30 & 32.63 & 31.22 & 32.05 & 0.783 & 7.76
 & \best{0.82} \\
 & PromptIR~\cite{potlapalli2023promptir}
 & 39.04 & 39.63 & 39.29 & 39.32 & 0.945 & 5.16
 & 32.18 & 32.60 & 31.23 & 32.00 & 0.779 & 7.75
 & \second{1.01} \\
 & PromptHSI~\cite{cheng2026prompthsi}
 & 37.41 & 37.38 & 37.17 & 37.32 & 0.923 & 6.50
 & \second{34.65} & 34.91 & \second{33.41} & 34.32 & \second{0.876} & \second{5.56}
 & 13.80 \\
 & MP-HSIR~\cite{wu2025mphsir}
 & \second{41.69} & \second{43.04} & \second{41.86} & \second{42.20} & \second{0.961} & \second{4.08}
 & 34.57 & \second{35.35} & 33.17 & \second{34.36} & 0.856 & 5.88
 & 2.60 \\
 & DAMP~\cite{wang2026damp}
 & 39.41 & 39.99 & 39.56 & 39.66 & 0.944 & 5.39
 & 32.95 & 33.33 & 31.98 & 32.75 & 0.813 & 6.66
 & 1.09 \\
\midrule
\multirow{4}{*}{Agent}
 & AgenticIR$^{*}$~\cite{zhu2025agenticir}
 & 35.83 & 36.52 & 35.91 & 36.09 & 0.909 & 6.78
 & 31.28 & 31.64 & 30.18 & 31.04 & 0.745 & 7.71
 & 638.16 \\
 & 4KAgent$^{*}$~\cite{zuo2025fourkagent}
 & 35.58 & 36.25 & 35.83 & 35.89 & 0.904 & 6.88
 & 30.91 & 31.32 & 29.85 & 30.70 & 0.732 & 7.84
 & 1304.24 \\
 & TIR-Agent$^{*}$~\cite{zhang2026tiragent}
 & 36.18 & 36.97 & 36.31 & 36.49 & 0.915 & 6.41
 & 31.50 & 31.74 & 30.41 & 31.21 & 0.759 & 7.57
 & 126.98 \\
\rowcolor[gray]{0.9}
\cellcolor{white} & \textbf{SHARP (Ours)}
 & \best{43.38} & \best{45.23} & \best{43.07} & \best{43.90} & \best{0.972} & \best{3.20}
 & \best{36.82} & \best{37.28} & \best{34.88} & \best{36.33} & \best{0.896} & \best{5.51}
 & 93.01 \\
\bottomrule
\end{tabular}%
}
\end{table*}

\begin{figure*}[t]
\centering
\def\figcellw{0.125\linewidth}
\def\figlb#1{\makebox[\figcellw][c]{#1}}
\def\figrow#1#2{%
  \noindent\includegraphics[width=\linewidth]{#1}\par\nointerlineskip\vskip 0.5pt
  \hbox to \linewidth{\fontsize{6pt}{7pt}\selectfont\rule[-1.5pt]{0pt}{6.5pt}#2\hss}%
  \par\nointerlineskip\vskip 1pt}
\vspace{-4pt}
\figrow{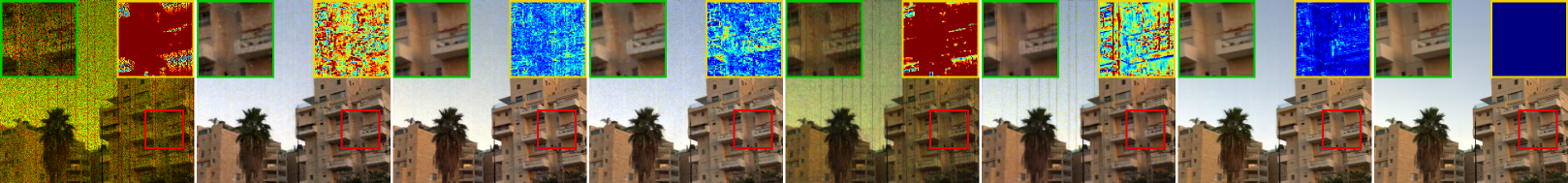}{%
  \figlb{Input\,/\,11.35}%
  \figlb{PromptHSI~\cite{cheng2026prompthsi}\,/\,25.68}%
  \figlb{MP-HSIR~\cite{wu2025mphsir}\,/\,30.14}%
  \figlb{DAMP~\cite{wang2026damp}\,/\,26.75}%
  \figlb{AgenticIR$^{*}$~\cite{zhu2025agenticir}\,/\,14.67}%
  \figlb{TIR-Agent$^{*}$~\cite{zhang2026tiragent}\,/\,24.98}%
  \figlb{SHARP (Ours)\,/\,35.77}%
  \figlb{GT\,/\,MPSNR (dB)}%
}
\figrow{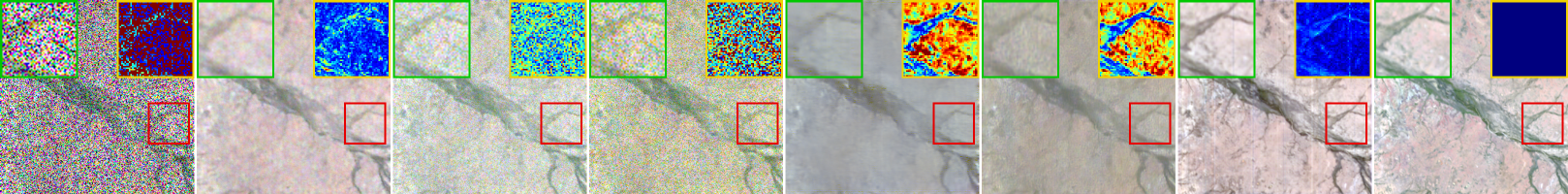}{%
  \figlb{Input\,/\,16.94}%
  \figlb{PromptHSI~\cite{cheng2026prompthsi}\,/\,31.60}%
  \figlb{MP-HSIR~\cite{wu2025mphsir}\,/\,30.10}%
  \figlb{DAMP~\cite{wang2026damp}\,/\,29.32}%
  \figlb{AgenticIR$^{*}$~\cite{zhu2025agenticir}\,/\,23.19}%
  \figlb{TIR-Agent$^{*}$~\cite{zhang2026tiragent}\,/\,25.07}%
  \figlb{SHARP (Ours)\,/\,34.47}%
  \figlb{GT\,/\,MPSNR (dB)}%
}
\caption{Visual comparison on the natural scene and remote sensing test sets. Top: group B with stripes, dead lines, impulse noise, missing pixels, and missing bands. Bottom: group C with haze, stripes, missing pixels, and missing bands.}
\label{fig3}
\vspace{-20pt}
\end{figure*}

\subsection{Shared Decision Model}
\label{sec:decision}

As $q$ is unavailable during restoration, we train a shared decision model on measured tool results to predict the gain and risk of candidates before execution and assess the result after execution. Unlike~\cite{zhang2026preactir}, it handles arbitrary band counts and shares its heads between both steps. As shown in Fig.~\ref{fig:2}(b), it consists of an encoder $E$, a transition network $\phi$, a quality head $\psi_q$, and a risk head $\psi_e$.

\noindent\textbf{Pre-Execution Planning.}
At each step, the candidates are the tools in $\mathcal{K}$ whose target degradations belong to the restoration target, whose applicability scopes cover the current input and $\mathcal{M}$, and whose costs fit $\beta_U$, together with stopping. Since the candidates include combination tools, multiple tools can collaborate within one step. $E$ shares parameters across bands, aggregates neighboring bands conditioned on the wavelengths in $\mathcal{M}$, and pools them into a latent representation of fixed dimension, so it handles arbitrary spatial sizes and band counts. $E$ encodes $Y$ and the current result $\hat{X}_t$ into $Z_0$ and $Z_t$. For each candidate $a$, $\phi$ predicts the latent representation after execution $\hat{Z}_{t+1}=\phi(Z_t,v_a)$ conditioned on a learnable encoding $v_a$, from which $\psi_q$ and $\psi_e$ estimate the quality change $\Delta\hat{q}_a$ and the severe-harm probability $\hat{e}_a$ as
\begin{equation}
  \begin{aligned}
    \Delta\hat{q}_a&=\psi_q(Z_0,\hat{Z}_{t+1})-\psi_q(Z_0,Z_t),\\
    \hat{e}_a&=\psi_e(Z_t,\hat{Z}_{t+1}),
  \end{aligned}
  \label{eq:8}
\end{equation}
where $\psi_q$ scores a latent representation with reference to $Z_0$, so that the predicted gains are additive over steps, and $\psi_e$ compares the representations before and after execution. All candidates are evaluated in a batch in the latent space without running any tool. Candidates with a high severe-harm probability or an expected noticeable drop in any metric are discarded, and the one with the highest predicted utility $u_U(\Delta\hat{q}_a)$ is executed, so restoration continues only when this utility is positive.

\noindent\textbf{Post-Execution Assessment.}
After execution, the actual result is encoded into $Z_{t+1}$, which replaces $\hat{Z}_{t+1}$ in Eq.~\eqref{eq:8} for the same heads to re-estimate the quality change and severe-harm probability. The result is accepted if the severe-harm probability is below a threshold, no metric drops noticeably, and the utility is positive. Otherwise, the previous result is kept, and the tool is excluded from reselection. This repeats until stopping is selected, the budget is exhausted, or a step limit is reached, and the last accepted result is the final output $\hat{X}$.

\noindent\textbf{Model Training.}
Training samples include degraded HSIs and intermediate results, so that the model can handle inputs at any step. For a current result $\hat{X}_t$ and a tool $a$, we execute $a$ and record the measured quality change $\Delta q_a$ and the severe-harm event $e_a$, which is $1$ if any metric drops by more than $\theta$ and $0$ otherwise. The training objective is
\begin{equation}
  \mathcal{L}\!=\!\ell_q(\Delta\hat{q}_a,\Delta q_a)\!+\!\gamma_1\ell_e(\hat{e}_a,e_a)\!+\!\gamma_2\|\hat{Z}_{t+1}\!-\!Z_{t+1}\|^2,
  \label{eq:9}
\end{equation}
where $\ell_q$ is the Smooth-L1 loss, $\ell_e$ is the binary cross-entropy, $Z_{t+1}$ is a fixed target in the last term, and $\gamma_1$ and $\gamma_2$ are weighting coefficients. The first two terms apply to both pre-execution planning and post-execution assessment, and the whole model is trained end-to-end.

\section{Experiments}
\subsection{Experimental Setup}

\begin{table*}[t]
\centering
\caption{Quantitative comparison on sensor generalization, unseen degradation, and real-world degradation. $^{\dagger}$ denotes results after training on the added degradation. Other notations follow Table~\ref{table1}.}
\vspace{-4pt}
\label{table2}
\footnotesize
\def\tabhd#1{\makebox[3.5em][c]{\fontsize{6.5}{7}\selectfont #1}}
\setlength{\tabcolsep}{1.5pt}
\renewcommand{\arraystretch}{1.2}
\setlength{\aboverulesep}{0pt}
\setlength{\belowrulesep}{0pt}
\resizebox{\linewidth}{!}{%
\begin{tabular}{>{\hspace{3.5pt}}c<{\hspace{3.5pt}} | >{\hspace{3.5pt}}c<{\hspace{3.5pt}} | ccc ccc | cc cc | ccc}
\toprule
\multirow{3}{*}{Type} & \multirow{3}{*}{Method}
 & \multicolumn{6}{c|}{Sensor Generalization}
 & \multicolumn{4}{c|}{Unseen Degradation}
 & \multicolumn{3}{c}{Real-World Degradation} \\
\cmidrule(lr){3-8} \cmidrule(lr){9-12} \cmidrule(lr){13-15}
 &
 & \multicolumn{3}{c}{KAIST} & \multicolumn{3}{c|}{DESIS}
 & \multicolumn{2}{c}{+ Motion Blur} & \multicolumn{2}{c|}{+ Crosstalk}
 & \multicolumn{3}{c}{EnMAP} \\
\cmidrule(lr){3-5} \cmidrule(lr){6-8} \cmidrule(lr){9-10} \cmidrule(lr){11-12} \cmidrule(lr){13-15}
 &
 & \tabhd{MPSNR$\uparrow$} & \tabhd{MSSIM$\uparrow$} & \tabhd{SAM$\downarrow$}
 & \tabhd{MPSNR$\uparrow$} & \tabhd{MSSIM$\uparrow$} & \tabhd{SAM$\downarrow$}
 & \tabhd{MPSNR$\uparrow$} & \tabhd{MPSNR$^{\dagger}\!\uparrow$}
 & \tabhd{MPSNR$\uparrow$} & \tabhd{MPSNR$^{\dagger}\!\uparrow$}
 & \tabhd{NIQE$\downarrow$} & \tabhd{BRISQUE$\downarrow$} & \tabhd{QSFL$\downarrow$} \\
\midrule
\multirow{5}{*}{All-in-one}
 & Restormer~\cite{zamir2022restormer}
 & 32.92 & 0.895 & 6.49 & 28.05 & 0.739 & 9.98
 & 32.22 & 32.84 & 33.49 & 34.20
 & 4.50 & 24.9 & 21.1 \\
 & PromptIR~\cite{potlapalli2023promptir}
 & 34.32 & 0.904 & 6.28 & 29.10 & 0.740 & 9.48
 & 32.48 & 33.18 & 33.04 & 33.89
 & 4.78 & 25.2 & 20.7 \\
 & PromptHSI~\cite{cheng2026prompthsi}
 & 31.12 & 0.860 & 8.42 & 30.94 & \second{0.828} & 7.14
 & 32.88 & 33.46 & 33.74 & 34.41
 & 4.63 & 26.1 & 21.0 \\
 & MP-HSIR~\cite{wu2025mphsir}
 & \second{36.90} & \second{0.926} & \second{4.85} & \second{31.36} & 0.816 & \second{7.01}
 & \second{35.27} & \second{35.83} & \second{36.56} & \second{37.12}
 & \second{4.39} & \second{24.3} & 20.4 \\
 & DAMP~\cite{wang2026damp}
 & 34.26 & 0.895 & 6.70 & 29.45 & 0.766 & 8.36
 & 32.44 & 33.13 & 33.67 & 34.61
 & 4.56 & 25.4 & \second{20.1} \\
\midrule
\multirow{4}{*}{Agent}
 & AgenticIR$^{*}$~\cite{zhu2025agenticir}
 & 31.65 & 0.873 & 7.91 & 28.34 & 0.717 & 9.06
 & 30.15 & 31.03 & 31.12 & 32.18
 & 5.13 & 26.5 & 21.9 \\
 & 4KAgent$^{*}$~\cite{zuo2025fourkagent}
 & 31.77 & 0.875 & 8.21 & 28.20 & 0.701 & 9.44
 & 29.62 & 30.56 & 30.56 & 31.67
 & 5.24 & 26.4 & 22.1 \\
 & TIR-Agent$^{*}$~\cite{zhang2026tiragent}
 & 32.18 & 0.886 & 7.36 & 28.41 & 0.733 & 8.76
 & 30.60 & 31.52 & 31.49 & 32.60
 & 4.97 & 26.1 & 21.7 \\
\rowcolor[gray]{0.9}
\cellcolor{white} & \textbf{SHARP (Ours)}
 & \best{39.29} & \best{0.943} & \best{3.78} & \best{33.73} & \best{0.860} & \best{6.59}
 & \best{37.14} & \best{38.07} & \best{38.34} & \best{39.26}
 & \best{4.19} & \best{23.6} & \best{19.4} \\
\bottomrule
\end{tabular}%
}
\end{table*}

\begin{figure*}[t]
\centering
\def\figcellw{0.125\linewidth}
\def\figlb#1{\makebox[\figcellw][c]{#1}}
\def\figrow#1#2{%
  \noindent\includegraphics[width=\linewidth]{#1}\par\nointerlineskip\vskip 0.5pt
  \hbox to \linewidth{\fontsize{6pt}{7pt}\selectfont\rule[-1.5pt]{0pt}{6.5pt}#2\hss}%
  \par\nointerlineskip\vskip 1pt}
\vspace{-4pt}
\figrow{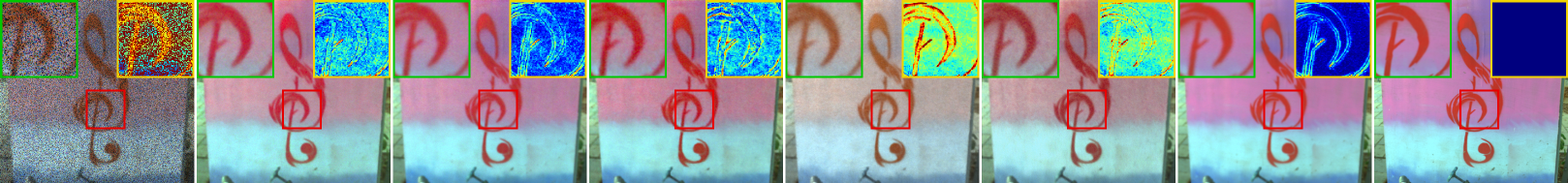}{%
  \figlb{Input\,/\,21.32}%
  \figlb{PromptHSI~\cite{cheng2026prompthsi}\,/\,34.08}%
  \figlb{MP-HSIR~\cite{wu2025mphsir}\,/\,37.21}%
  \figlb{DAMP~\cite{wang2026damp}\,/\,34.93}%
  \figlb{AgenticIR$^{*}$~\cite{zhu2025agenticir}\,/\,30.45}%
  \figlb{TIR-Agent$^{*}$~\cite{zhang2026tiragent}\,/\,31.19}%
  \figlb{SHARP (Ours)\,/\,43.22}%
  \figlb{GT\,/\,MPSNR (dB)}%
}
\figrow{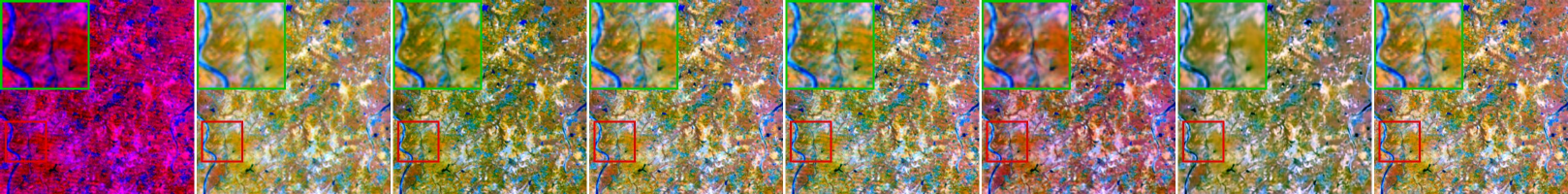}{%
  \figlb{Input}%
  \figlb{PromptIR~\cite{potlapalli2023promptir}}%
  \figlb{PromptHSI~\cite{cheng2026prompthsi}}%
  \figlb{MP-HSIR~\cite{wu2025mphsir}}%
  \figlb{DAMP~\cite{wang2026damp}}%
  \figlb{AgenticIR$^{*}$~\cite{zhu2025agenticir}}%
  \figlb{TIR-Agent$^{*}$~\cite{zhang2026tiragent}}%
  \figlb{SHARP (Ours)}%
}
\caption{Visual comparison on unseen and real-world degradations. Top: direct testing under blur, missing pixels, and spectral crosstalk. Bottom: an EnMAP image with real composite degradations of stripes, noise, and missing bands.}
\label{fig4}
\vspace{-20pt}
\end{figure*}

\noindent\textbf{Datasets.} We use natural scene datasets ARAD-1K~\cite{arad2022ntire} and ICVL~\cite{arad2016icvl}, and remote sensing images collected from EnMAP~\cite{guanter2015enmap}, EMIT~\cite{green2020emit}, and AVIRIS-NG~\cite{chapman2019avirisng}. They are merged and split into training, validation, and test sets at a ratio of about 8:1:1 with no scene overlap, and the test set is used only for evaluation. The training set contains about 180k patches of size $64\times64$, where remote sensing images are sampled with random band subsets for diverse spectral configurations. The test set contains 70 natural scene regions and 60 remote sensing regions. In addition, we evaluate sensor generalization on KAIST~\cite{choi2017kaist} and collected DESIS~\cite{alonso2019desis} data, real-world degradation on unseen EnMAP scenes with real composite degradations, and user requirements on the Samson dataset~\cite{zhu2017unmixing}.

\noindent\textbf{Degradation Settings.} The degradations include global Gaussian–Poisson noise, stripes, dead lines, impulse noise, missing pixels, missing bands, blur, and downsampling, with haze added for remote sensing scenes. Each image receives two to five of them, ordered as in real imaging. Each test region appears in all three groups. Group A contains seen sequences, whose complete sequence appears in the training set. Group B contains unseen sequences, where the complete sequence is unseen but every pair of adjacent degradations is seen. Group C contains unseen compositions, where neither the combination nor any pair of adjacent degradations appears in the training set.

\noindent\textbf{Compared Methods and Evaluation Metrics.} We compare SHARP with all-in-one models, Restormer~\cite{zamir2022restormer}, PromptIR~\cite{potlapalli2023promptir}, PromptHSI~\cite{cheng2026prompthsi}, MP-HSIR~\cite{wu2025mphsir}, and DAMP~\cite{wang2026damp}, and restoration agents, AgenticIR~\cite{zhu2025agenticir}, 4KAgent~\cite{zuo2025fourkagent}, and TIR-Agent~\cite{zhang2026tiragent}. Each method, including SHARP, is trained once on the merged data, and the RGB agents take false-color inputs and use the public HSI tools in the first row of Table~\ref{table3}, which exclude the compared methods. Details are in \cref{sec:supp_baselines}. Full-reference metrics are MPSNR, MSSIM, and SAM, while no-reference metrics are NIQE~\cite{mittal2013niqe}, BRISQUE~\cite{mittal2012brisque}, and QSFL~\cite{yang2017qsfl}, the latter two averaged over bands, and unmixing uses SAD and RMSE.

\noindent\textbf{Implementation Details.} The coding agent is Codex with GPT-6.1 Sol, under a construction budget of 72 hours on eight NVIDIA RTX 3090 GPUs, and its design priors exclude all compared methods. The shared decision model is trained using AdamW~\cite{loshchilov2019adamw} with learning rate $2\times10^{-4}$ and batch size 128 for up to 6000 iterations, starting once every degradation has a base tool. The weights of $u_U$ on $q$ are 0.25, 10, and 1 for spectral fidelity and 1, 10, and 0.1 otherwise, and $U$ is given only in the user requirement analysis. Thresholds $\epsilon$ and $\theta$ are the 95th percentiles of the average and per-sample metric variations across repeated trainings of a tool on the validation set, namely 0.05 dB, 0.0005, and 0.05$^\circ$ for $\epsilon$ and 0.5 dB, 0.005, and 0.5$^\circ$ for $\theta$. Moreover, $\xi$ equals $\epsilon$, $\eta$ is 5\%, and $\delta$ is 1.2 times $R_U$ after the most recent retraining. The lower confidence bound is the 5th percentile of 512 bootstrap resamples.

\subsection{Comparison with State-of-the-Art Methods}

\noindent\textbf{Main Results.} Table~\ref{table1} reports the quantitative results. SHARP achieves the best results and is the only agent that surpasses the all-in-one models, exceeding the second-best MP-HSIR in overall MPSNR by 1.70 dB and 1.97 dB on the two test sets. We attribute the larger margin on the remote sensing set to varying band counts, which SHARP handles with tools matched to each spectral configuration instead of mapping them to fixed input channels. Within each test set, the three groups have close input MPSNR, yet performance drops on group C without seen adjacent pairs, mainly on remote sensing, while the unseen sequences in group B show no clear effect. Beyond accuracy, SHARP is also the fastest among agents at 93.01 s per image. As shown in Fig.~\ref{fig3}, the compared methods leave residual noise, stripes, or haze with color shifts, whereas SHARP recovers clearer structures. More quantitative and visual results are provided in \cref{sec:supp_results}.

\noindent\textbf{Sensor Generalization.} To examine generalization to unseen sensors, we test all methods on KAIST and DESIS, whose sensors are absent from the training data. All methods are tested without fine-tuning, and the degradation settings follow those of the main experiments. As shown in Table~\ref{table2}, SHARP achieves the best results in all three metrics and exceeds MP-HSIR in MPSNR by 2.39 dB and 2.37 dB on KAIST and DESIS, respectively, margins even larger than those in Table~\ref{table1}. This advantage arises from the diverse spectral configurations of the built tools and the decision model's wavelength-conditioned encoder.

\noindent\textbf{Unseen Degradation.} To examine adaptation to unseen degradations, we separately add motion blur and spectral crosstalk to the original combinations, as detailed in \cref{sec:supp_degradation}. We test each method directly and after training on the same data for a comparable time. During training, all-in-one models are fine-tuned, and the compared agents receive a Restormer tool trained for the added degradation. SHARP builds its own tools and updates its decision model. As shown in Table~\ref{table2}, SHARP retains its lead over MP-HSIR in direct testing, by 1.87 dB and 1.78 dB, as risk-aware selection and rollback avoid harmful steps. After training, all agents gain 0.92 dB and 1.05 dB on average, more than the 0.63 dB and 0.75 dB of the all-in-one models, since new tools leave existing ones intact, whereas fine-tuning must fit the new degradation into shared parameters. In the first row of Fig.~\ref{fig4}, the compared methods show crosstalk-induced color shifts and blur, whereas SHARP restores faithful colors and sharper structures.

\noindent\textbf{Real-World Degradation.} We test all methods on real EnMAP images with stripes, global noise, blur, haze, and missing bands. Without ground truth, we use no-reference metrics. As shown in Table~\ref{table2}, SHARP achieves the best NIQE, BRISQUE, and QSFL, benefiting from its diverse tool pool and its decision model, which selects and verifies tools for each input without clean references. In the second row of Fig.~\ref{fig4}, PromptHSI, AgenticIR, and TIR-Agent show evident color shifts, while MP-HSIR and DAMP leave residual stripes, and some results are also blurry. In contrast, SHARP removes the stripes without color shifts and preserves sharp land-cover boundaries.

\subsection{Ablation Study and Analysis}

\begin{table}[t]
\centering
\caption{Ablation study on both test sets.}
\vspace{-4pt}
\label{table3}
\footnotesize
\def\tabhd#1{{\fontsize{6.5}{7}\selectfont #1}}
\def\deshd#1{{\fontsize{7}{7.5}\selectfont #1}}
\def\no{\textcolor[gray]{0.6}{$\times$}}
\setlength{\tabcolsep}{2.3pt}
\renewcommand{\arraystretch}{1.2}
\setlength{\aboverulesep}{0pt}
\setlength{\belowrulesep}{0pt}
\resizebox{\linewidth}{!}{%
\begin{tabular}{ccc | cc | ccc}
\toprule
\multicolumn{3}{c|}{\deshd{Tool Construction}} & \multicolumn{2}{c|}{\deshd{Decision Model}}
 & \multirow{2}{*}{\tabhd{MPSNR$\uparrow$}} & \multirow{2}{*}{\tabhd{MSSIM$\uparrow$}} & \multirow{2}{*}{\tabhd{SAM$\downarrow$}} \\
\cmidrule(lr){1-3} \cmidrule(lr){4-5}
\deshd{Built Tools} & \deshd{Coordinator} & \deshd{Adapter} & \deshd{Prediction} & \deshd{Assessment} & & & \\
\midrule
\no        & \no        & \no        & \checkmark & \checkmark & 34.10 & 0.842 & 8.18 \\
\checkmark & \no        & \checkmark & \checkmark & \checkmark & 38.29 & 0.908 & 5.58 \\
\checkmark & \checkmark & \no        & \checkmark & \checkmark & 37.35 & 0.889 & 6.31 \\
\checkmark & \checkmark & \checkmark & \no        & \no        & 36.41 & 0.875 & 6.76 \\
\checkmark & \checkmark & \checkmark & \no        & \checkmark & 37.07 & 0.887 & 6.47 \\
\checkmark & \checkmark & \checkmark & \checkmark & \no        & 38.58 & 0.910 & 5.35 \\
\rowcolor[gray]{0.9}
\checkmark & \checkmark & \checkmark & \checkmark & \checkmark & \best{40.11} & \best{0.934} & \best{4.36} \\
\bottomrule
\end{tabular}%
}
\vspace{-4pt}
\end{table}

\begin{figure}[t]
    \centering
    \includegraphics[width=1.0\linewidth]{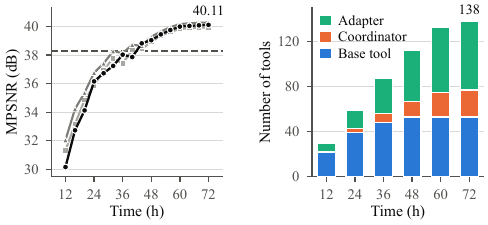}
    \vskip -10pt
     \caption{Self-improvement of SHARP during construction. Left: average MPSNR on both test sets, where the dashed line marks MP-HSIR~\cite{wu2025mphsir}. Right: tool pool composition.}
    \vskip -10pt
    \label{fig5}
\end{figure}

\noindent\textbf{Ablation Study.} Table~\ref{table3} reports ablation studies. Replacing the built tools with collected public HSI restoration models causes the largest MPSNR drop of 6.01 dB, showing that tool construction contributes the most. Removing the coordinator or the adapter lowers MPSNR by 1.82 dB and 2.76 dB, respectively. For the decision model, replacing both pre-execution prediction and post-execution assessment with the best fixed order selected on the validation set lowers MPSNR by 3.70 dB. On this basis, adding assessment back recovers 0.66 dB, selecting tools with prediction recovers 2.17 dB, and combining both performs best.

\noindent\textbf{Self-Improvement Analysis.} To examine whether SHARP improves as its gaps are filled, we take a snapshot of the tool pool every 4 hours during the 72-hour construction. For each snapshot, we train the shared decision model and evaluate it on both test sets for analysis only. We repeat the construction three times. The run with the median final MPSNR is reported in Table~\ref{table1} and shown as the black line in Fig.~\ref{fig5}.  In the left panel, the MPSNR of the three runs fluctuates but rises above the 38.28 dB achieved by MP-HSIR between 36 and 44 hours, and their final results are close. The right panel shows the tool composition of the run in black. Base tools dominate the early stage, where MPSNR rises rapidly. After 48 hours, only coordinators and adapters are added, and MPSNR continues to rise slowly.

\begin{table}[t]
\centering
\caption{Restoration and unmixing results on the Samson dataset under different user requirements.}
\vspace{-4pt}
\label{table4}
\footnotesize
\def\tabhd#1{\makebox[4.3em][c]{\fontsize{6.5}{7}\selectfont #1}}
\def\rowlb#1{{\fontsize{7}{7.5}\selectfont #1}}
\setlength{\tabcolsep}{0.5pt}
\renewcommand{\arraystretch}{1.2}
\setlength{\aboverulesep}{0pt}
\setlength{\belowrulesep}{0pt}
\resizebox{\linewidth}{!}{%
\begin{tabular}{>{\hspace{2.5pt}}c<{\hspace{2.5pt}} | cccc | cc}
\toprule
\rowlb{Requirement}
 & \tabhd{MPSNR$\uparrow$} & \tabhd{SAM$\downarrow$} & \tabhd{Time (s)$\downarrow$} & \tabhd{Mem. (GB)$\downarrow$}
 & \tabhd{SAD$\downarrow$} & \tabhd{RMSE$\downarrow$} \\
\midrule
\rowlb{Fidelity} & \best{37.62} & 8.34 & 76.8 & 1.37 & 10.6 & 0.328 \\
\rowlb{Spectral} & 37.18 & \best{7.26} & 74.3 & 1.41 & \best{9.1} & \best{0.314} \\
\rowlb{Runtime}  & 36.41 & 9.17 & \best{43.6} & 1.72 & 11.8 & 0.334 \\
\rowlb{Memory}   & 36.27 & 9.23 & 104.2 & \best{1.19} & 12.7 & 0.337 \\
\bottomrule
\end{tabular}%
}
\vspace{-8pt}
\end{table}

\begin{figure}[t]
    \centering
    \includegraphics[width=1.0\linewidth]{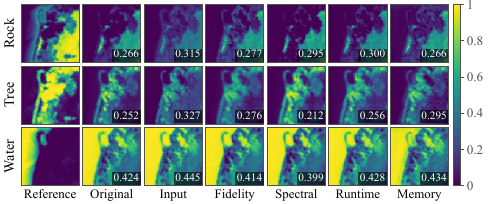}
    \vskip -8pt
    \caption{Abundance maps on the Samson dataset under different user requirements. The number in each map is the RMSE. Reference is the ground truth, and Original uses the clean HSI.}
    \vskip -10pt
    \label{fig6}
\end{figure}

\noindent\textbf{User Requirement Analysis.} We evaluate user requirements on the Samson dataset, synthesizing 50 degraded versions as in the main experiments. SHARP restores each version under four requirements: fidelity first, spectral fidelity first, and tight runtime and memory budgets derived from the tool cost ranking. We then unmix the results, extracting endmembers with VCA~\cite{nascimento2005vca} and estimating abundances with FCLS~\cite{heinz2001fcls}. As shown in Table~\ref{table4}, the spectral fidelity requirement reduces SAM from 8.34$^\circ$ to 7.26$^\circ$ and yields the lowest SAD and RMSE. The runtime and memory requirements reduce the runtime to 43.6 s and the peak memory to 1.19 GB, while increasing SAM by 0.83$^\circ$ and 0.89$^\circ$, respectively. In Fig.~\ref{fig6}, all four requirements yield lower abundance errors than the degraded input, and the spectral fidelity requirement gives the lowest average error.

\section{Conclusion}

We presented SHARP, an HSI restoration agent that improves by filling its capability gaps. It locates coverage and decision gaps through capability measurement, filling the former with tools built by a coding agent and the latter with a retrained shared decision model. The decision model predicts tool effects before execution and assesses results afterward, allowing SHARP to plan restoration under user requirements. Experiments show that SHARP outperforms existing all-in-one models and restoration agents on the main test sets and in sensor generalization, unseen degradation, and real-world degradation. Ablation studies and further analysis validate its design. However, like other agents, SHARP requires longer training and inference than all-in-one models. In future work, we will explore more efficient self-improvement and faster tool execution.

\section*{LLM Usage Statement}
Claude and Grammarly were used for language editing of the manuscript, namely grammar and wording, and Claude also assisted in writing plotting scripts for figures. All technical content, experiments, and conclusions were produced and verified by the authors. SHARP itself uses Codex with GPT-6.1 Sol as its coding agent, as described in \cref{sec:construction}.

{
    \small
    \bibliographystyle{ieeenat_fullname}
    \bibliography{main}
}

\clearpage
\maketitlesupplementary
\setcounter{section}{0}
\setcounter{figure}{0}
\setcounter{table}{0}
\setcounter{equation}{0}
\renewcommand{\thesection}{S\arabic{section}}
\renewcommand{\thefigure}{S\arabic{figure}}
\renewcommand{\thetable}{S\arabic{table}}
\renewcommand{\theequation}{S\arabic{equation}}
\renewcommand{\theHsection}{S\arabic{section}}
\renewcommand{\theHfigure}{S\arabic{figure}}
\renewcommand{\theHtable}{S\arabic{table}}
\renewcommand{\theHequation}{S\arabic{equation}}
\renewcommand{\topfraction}{0.9}
\renewcommand{\dbltopfraction}{0.9}
\renewcommand{\textfraction}{0.07}
\renewcommand{\floatpagefraction}{0.8}
\renewcommand{\dblfloatpagefraction}{0.8}
\setcounter{topnumber}{3}
\setcounter{dbltopnumber}{2}
\setcounter{totalnumber}{4}

\FloatBarrier
\section{Datasets}
\label{sec:supp_datasets}

\begin{table*}[!t]
\centering
\caption{Datasets used in our experiments. Bands gives the original band count, with the bands retained after removing invalid sensor bands in parentheses. Patches gives the number and spatial size of the patches used from each dataset. For the first five datasets, the first line counts the training and validation patches after augmentation, and the second line counts the test regions.}
\vspace{-4pt}
\label{tab:supp_datasets}
\footnotesize
\setlength{\tabcolsep}{5pt}
\renewcommand{\arraystretch}{1.15}
\providecommand{\twoline}[2]{\begin{tabular}[c]{@{}c@{}}#1\\#2\end{tabular}}
\begin{tabular}{lllccl c}
\toprule
Dataset & Sensor & Platform & Bands & Wavelength (nm) & Usage & Patches \\
\midrule
ARAD-1K~\cite{arad2022ntire}  & Specim IQ           & Ground     & 31        & 400--700  & Train / Val / Test & \twoline{45,360 of $64\times64$}{50 of $482\times512$} \\
ICVL~\cite{arad2016icvl}      & Specim PS Kappa DX4 & Ground     & 31        & 400--700  & Train / Val / Test & \twoline{66,927 of $64\times64$}{20 of $512\times512$} \\
EnMAP~\cite{guanter2015enmap} & EnMAP HSI           & Spaceborne & 224 (219) & 418--2445 & Train / Val / Test & \twoline{13,540 of $64\times64$}{20 of $256\times256$} \\
EMIT~\cite{green2020emit}     & EMIT                & ISS        & 285 (255) & 381--2493 & Train / Val / Test & \twoline{22,800 of $64\times64$}{20 of $256\times256$} \\
AVIRIS-NG~\cite{chapman2019avirisng} & AVIRIS-NG    & Airborne   & 425 (380) & 380--2510 & Train / Val / Test & \twoline{33,040 of $64\times64$}{20 of $256\times256$} \\
\midrule
KAIST~\cite{choi2017kaist}    & Grasshopper3 + VariSpec LCTF & Ground & 28   & 420--720  & Sensor generalization & 25 of $512\times512$ \\
DESIS~\cite{alonso2019desis}  & DESIS              & ISS        & 60 & 400--1000 & Sensor generalization & 20 of $256\times256$ \\
\midrule
EnMAP~\cite{guanter2015enmap}       & EnMAP HSI           & Spaceborne & 224       & 418--2445 & Real-world degradation & 30 of $256\times256$ \\
\midrule
Samson~\cite{zhu2017unmixing} & SAMSON              & Airborne   & 156       & 401--889  & User requirements & 1 of $95\times95$ \\
\bottomrule
\end{tabular}
\end{table*}

Table~\ref{tab:supp_datasets} summarizes all datasets used in our experiments.

\noindent\textbf{Training and Main Test Data.}
We use the natural scene datasets ARAD-1K~\cite{arad2022ntire} and ICVL~\cite{arad2016icvl} and remote sensing images from EnMAP~\cite{guanter2015enmap}, EMIT~\cite{green2020emit}, and AVIRIS-NG~\cite{chapman2019avirisng}. After removing invalid sensor bands, the three remote sensing sensors retain 219, 255, and 380 bands, respectively, and differ greatly in band count, wavelength range, and spectral sampling. We merge these data and split them by source scene into training, validation, and test sets at a ratio of about 8:1:1. The three sets share no scene, so adjacent regions of the same scene never appear in different sets.

Natural scene patches use all 31 bands. For remote sensing patches, we sort the valid bands of each sensor by center wavelength and select a spectral subset with one of four sampling schemes chosen with roughly equal probability. Full sampling uses all valid bands. The other three schemes first choose a band count from $\{73, 96, 128, 160, 192, 256, 320, 380\}$ that does not exceed the number of valid bands, and then select that many bands by their own rules. Contiguous sampling takes adjacent bands from a random starting band, uniform sampling takes bands evenly spaced over the valid wavelength range, and random sampling draws bands without replacement and sorts them by wavelength. Each patch keeps the true center wavelengths of its selected bands, so the training data cover diverse spectral configurations.

We further augment the remote sensing patches in the training and validation sets by rotation, flipping, and multi-scale cropping from the original images, which yields 10 versions of each patch position. Each transform is applied identically to all bands and the validity mask of the clean image before degradation, so it changes only the spatial content and leaves the spectra unchanged. Augmentation is applied after the scene split, so all versions of a scene stay in the same set. After augmentation, the training and validation data form a development corpus of about 180k patches of size $64\times64$, of which 151,627 patches are used for training and 30,040 patches are reserved for validation.

The validation set $\mathcal{V}$ consists of scenes outside the training scenes and uses the same patch size, band sampling, and degradation generation as the training set. We further divide it into a calibration part and a holdout part. The calibration part is used for capability measurement, admission threshold calibration, checkpoint selection, and selection regret. The holdout part takes no part in any training, threshold selection, or model selection, and is used only for the analysis of the decision model in Sec.~\ref{sec:supp_method}. The decision model is updated only on states from the training set.

The test set is used only after all tools, the decision model, and the thresholds are frozen, and takes no part in training, threshold calibration, or model selection. The natural scene test set contains 50 regions of size $482\times512$ from ARAD-1K and 20 regions of size $512\times512$ from ICVL. The remote sensing test set contains 20 regions of size $256\times256$ from each of EnMAP, EMIT, and AVIRIS-NG, each using all valid bands of its sensor. We degrade each region once with a sequence from each of groups A, B, and C, which gives 210 natural scene and 180 remote sensing test samples.

\noindent\textbf{Generalization and Application Data.}
The sensors of KAIST~\cite{choi2017kaist} and DESIS~\cite{alonso2019desis} are absent from the training data. For KAIST, we use 28 bands and select one $512\times512$ region from each of 25 scenes. For DESIS, we use the L2A analysis-ready product, which bins the 235 sensor bands to a spacing of about 10\,nm and gives 60 bands. After discarding invalid borders and large no-data areas, we select two $256\times256$ regions from each of 10 scenes. Both are degraded with groups A, B, and C as in the main experiments, which gives 75 and 60 test samples, respectively.

For real-world degradation, we additionally collect EnMAP L2A data and select 30 images of size $256\times256$. They contain real composite degradations including stripes, global noise, blur, haze, and missing bands. Unlike the training data, we keep all 224 bands, so missing bands remain part of the degradation. Since no clean reference is available, we evaluate them with no-reference metrics NIQE~\cite{mittal2013niqe}, BRISQUE~\cite{mittal2012brisque}, and QSFL~\cite{yang2017qsfl} and visual results.

Samson~\cite{zhu2017unmixing} contains one $95\times95$ image with its endmembers, rock, tree, and water. We synthesize 50 degraded versions of it as in the main experiments and run SHARP under four user requirements.

\FloatBarrier
\section{Degradation Settings}
\label{sec:supp_degradation}

\noindent\textbf{Degradation Models.}
Let $I\in[0,1]^{B\times H\times W}$ denote the input of a degradation and $\tilde{I}$ its output, where $I_{m,i,j}$ is the value of band $m$ at row $i$ and column $j$, and $I_m$ is the image of band $m$. Parameters are drawn at random within the given ranges, where the first range applies to natural scenes and the second to remote sensing images. Some parameters vary smoothly across bands. We generate a random curve that is smooth across bands and map it linearly to the given range, so adjacent bands are degraded similarly while different bands still differ. The result is clipped to $[0,1]$ after each degradation.

\textit{Gaussian--Poisson Noise.}
This type simulates signal-dependent shot noise and signal-independent readout noise,
\begin{equation}
  \tilde{I}=\mathrm{Poisson}(\kappa I)/\kappa+n,
  \label{eq:supp_noise}
\end{equation}
where $\mathrm{Poisson}(\cdot)$ draws a Poisson sample for each element, a larger peak $\kappa$ gives weaker shot noise, and $n$ is zero-mean Gaussian noise whose standard deviation $\sigma_m$ in band $m$ varies smoothly across bands. $\kappa$ ranges over 140--1400 and 220--1600, and $\sigma_m$ over 0.003--0.09 and 0.001--0.075.

\textit{Stripes.}
This type simulates column stripes caused by nonuniform detector responses in push-broom sensors. We randomly select 0.02--0.18 and 0.015--0.13 of the columns as stripe columns. For each stripe column $j$, the stripe intensity $\zeta_{m,j}$ varies smoothly across bands, can be positive or negative, and is shared by all rows, while $\zeta_{m,j}=0$ for the other columns. Multiplicative and additive stripes are
\begin{align}
  \tilde{I}_{m,i,j}&=(1+\zeta_{m,j})\,I_{m,i,j}, \label{eq:supp_stripe_mul}\\
  \tilde{I}_{m,i,j}&=I_{m,i,j}+\zeta_{m,j}, \label{eq:supp_stripe_add}
\end{align}
where $|\zeta_{m,j}|$ is at most 0.03--0.29 and 0.02--0.22 in the multiplicative form and 0.02--0.25 and 0.015--0.19 in the additive form.

\textit{Dead Lines.}
This type simulates failed detector elements. We randomly select 0.008--0.075 and 0.005--0.05 of the columns as dead columns and 0.08--0.55 and 0.04--0.42 of the bands as affected bands, and set the dead columns to zero in every affected band, so the same columns fail in all affected bands.

\textit{Impulse Noise.}
This type simulates saturated or failed individual elements. We randomly select 0.001--0.04 and 0.0005--0.022 of all elements, independently for each element, and set each selected element to 0 or 1 at random.

\textit{Missing Pixels.}
This type simulates values lost in transmission or storage. We randomly select 0.05--0.45 of all elements in both domains and set them to zero. Since the elements are selected independently, the missing positions differ across bands.

\textit{Missing Bands.}
This type simulates the failure of entire bands. We set a random range of contiguous bands to zero, which covers 0.03--0.32 and 0.015--0.22 of all bands.

\textit{Blur.}
This type simulates optical point spread,
\begin{equation}
  \tilde{I}_m=\mathrm{GaussBlur}(I_m;\,\omega_m),
  \label{eq:supp_blur}
\end{equation}
where $\mathrm{GaussBlur}(\cdot\,;\omega_m)$ is a two-dimensional Gaussian filter with standard deviation $\omega_m$. Since $\omega_m$ varies smoothly across bands, different bands are blurred to different extents. $\omega_m$ ranges over 0.3--3.0 and 0.2--2.2.

\textit{Downsampling.}
This type simulates coarse spatial resolution,
\begin{equation}
  \tilde{I}=\mathrm{Up}_r\big(\mathrm{Down}_r(I)\big),
  \label{eq:supp_down}
\end{equation}
where $\mathrm{Down}_r$ shrinks the spatial size to $1/r$ by linear interpolation, $\mathrm{Up}_r$ restores the original size by cubic interpolation, and the factor $r$ is 2, 3, or 4. The degraded image thus keeps the size of the clean image but loses its details.

\textit{Haze.}
This type is applied only to remote sensing images and simulates the loss of contrast and the spectral shift caused by atmospheric scattering,
\begin{equation}
  \tilde{I}=T\odot I+(1-T)\odot\mu,
  \label{eq:supp_haze}
\end{equation}
where $\odot$ is the element-wise product, and the transmission $T\in[0,1]^{B\times H\times W}$ adds a spatially varying field to a spectral curve that varies smoothly across bands, so the haze density varies across bands and positions. The airlight spectrum $\mu$ is the 99.5th percentile of the scene reflectance, scaled by 1.05 and smoothed across bands, and is the same at all positions. The spectral curve of $T$ ranges over 0.48--0.99, and the spatial field has an amplitude of 0.03--0.27.

\noindent\textbf{Imaging Order.}
Degradations are applied in the order of the physical imaging stages. Haze comes first, followed by blur, downsampling, multiplicative stripes and dead lines, Gaussian--Poisson noise with additive stripes and impulse noise, and finally missing pixels and missing bands. Degradations within the same stage have no fixed order, and a random seed determines a reproducible permutation.

\noindent\textbf{Training Sequences and Test Groups.}
Natural scenes and remote sensing each have 48 training degradation sequences, 12 each with two, three, four, and five degradations. We divide the test samples into three groups by the relation between their sequences and the training sequences of the same domain. In group A, the complete ordered sequence appears in training. In group B, the complete sequence is unseen, but every pair of adjacent degradations appears in training. In group C, neither the combination nor any pair of adjacent degradations appears in training. The three groups have close input difficulty. Their average input MPSNR is 22.53, 22.28, and 22.04\,dB on the natural scene test set and 24.92, 24.65, and 24.41\,dB on the remote sensing test set, differing by about 0.5\,dB.

\noindent\textbf{Unseen Degradations.}
In the unseen degradation experiments, we insert motion blur or spectral crosstalk into the original sequences at its physical stage, keeping the original degradations and their order. Motion blur simulates the motion of the platform or the target during imaging and is inserted before blur,
\begin{equation}
  \tilde{I}_m=\mathrm{MotionBlur}(I_m;\,\tau_m),
  \label{eq:supp_motion}
\end{equation}
where $\mathrm{MotionBlur}(\cdot\,;\tau_m)$ convolves the image with a linear motion kernel of length 7 in direction $\tau_m$, drawn independently for each band between $0^\circ$ and $180^\circ$. Spectral crosstalk simulates the mixing of spectral responses between adjacent bands and is inserted before the noise and missing-data degradations,
\begin{equation}
  \tilde{I}_m=0.6\,I_m+0.2\,I_{m-1}+0.2\,I_{m+1},
  \label{eq:supp_crosstalk}
\end{equation}
where the first and last bands use themselves in place of the missing neighbor. Other settings follow the main experiments.

\FloatBarrier
\section{Compared Methods}
\label{sec:supp_baselines}

\noindent\textbf{All-in-One Models.}
Restormer~\cite{zamir2022restormer}, PromptIR~\cite{potlapalli2023promptir}, PromptHSI~\cite{cheng2026prompthsi}, MP-HSIR~\cite{wu2025mphsir}, and DAMP~\cite{wang2026damp} handle all degradations with a single network whose number of input channels is fixed by design. However, HSIs from different sensors differ greatly in band count and wavelength range, and our data contain 28 to 380 bands, so these models cannot take the native inputs directly and require each image to be mapped to a fixed number of channels. To train and test them on the same data, we use an anchor mapping based on physical wavelengths. We first divide the valid native bands of each input into interleaved groups of at most 60 bands, each covering the full spectral range. For each group, we place 160 equally spaced anchors between its first and last valid wavelengths, linearly interpolate the group to these anchors by physical wavelength, and feed it to the model. The output is linearly interpolated back to the native bands of the group, and the groups are interleaved back into the full image. Since each group of at most 60 bands is interpolated to 160 anchors, this mapping does not compress the original spectra. All metrics are computed on the original valid bands, and the generalization and real-world data are processed in the same way.

\begin{table}[t]
\centering
\caption{MPSNR (dB) of Restormer with different numbers of anchors on the validation set.}
\vspace{-4pt}
\label{tab:supp_anchor}
\footnotesize
\setlength{\tabcolsep}{8pt}
\renewcommand{\arraystretch}{1.15}
\begin{tabular}{cccc}
\toprule
Anchors & Natural Scene & Remote Sensing & Average \\
\midrule
64  & 41.26 & 31.21 & 36.23 \\
96  & 41.74 & 30.97 & 36.35 \\
128 & 40.81 & 31.18 & 35.99 \\
160 & \best{42.07} & \best{31.32} & \best{36.70} \\
256 & 41.63 & 31.24 & 36.44 \\
\bottomrule
\end{tabular}
\vspace{-8pt}
\end{table}

The number of anchors determines the input channels of the models and thus affects their capacity and computational cost. Taking Restormer as an example, we train five models with 64, 96, 128, 160, and 256 anchors for 97,200 updates each and compare them on the same 128 natural scene and 128 remote sensing validation samples. As shown in Table~\ref{tab:supp_anchor}, 160 anchors give the highest MPSNR in both domains, and 256 anchors bring no further gain, so we use 160 anchors for all all-in-one models.

\noindent\textbf{Difference from SHARP.}
The all-in-one models interpolate all inputs to 160 bands and process them with a single network. In contrast, SHARP adapts to the spectral interface of each tool. Tools that support variable band counts directly take the native bands, wavelengths, and valid-band masks. Fixed-band tools divide the native HSI into overlapping 60-band views that cover the full spectral range, process each view, and write the results back to the native bands with fusion. Different tools can therefore use different band configurations. The decision model selects tools on the native bands using the wavelengths, band count, and valid bands, and the coordinators and adapters fuse the results of multiple tools across regions and bands.

\noindent\textbf{Restoration Agents.}
AgenticIR~\cite{zhu2025agenticir}, 4KAgent~\cite{zuo2025fourkagent}, and TIR-Agent~\cite{zhang2026tiragent} are designed for RGB images. We keep their original decision frameworks and replace only the perception input and the tool pool. AgenticIR and 4KAgent keep their perception, planning, tool scheduling, result comparison, reflection, and rollback, with GPT-6.1 Sol as the multimodal large language model for planning. TIR-Agent keeps its policy network for tool selection. The perception input consists of false-color images. We sort the valid bands by wavelength and take 9 equally spaced bands to form 3 false-color views. The tools operate on the full HSI, and their outputs keep the original band count.

The three agents share the same tool pool of 9 public HSI restoration tools from ILRNet~\cite{ye2024ilrnet}, HSDT~\cite{lai2023hsdt}, TDSAT~\cite{zhang2024tdsat}, PHID~\cite{pan2023phid}, SLDR~\cite{pan2023sldr}, DPHSIR~\cite{lai2022dphsir}, HSISR~\cite{li2021hsisr}, and T2HyDHZ~\cite{tang2024t2hydhz}, where DPHSIR provides two tools. We select them from the collected public tools by interface usability, efficiency, task coverage, and redundancy, removing tools with unstable interfaces, duplicated functions, incomplete components, or excessive inference time, while keeping the main restoration abilities of denoising, destriping, deblurring, super-resolution, dehazing, and missing-data completion. All tools use the pretrained weights released by their authors without retraining on our data, and the tool pool excludes the compared methods. Existing restoration agents are designed to call off-the-shelf tools, so we follow this setting, and these tools represent the currently available HSI restoration toolset. The same tools are used in the first row of Table~\ref{table3}.

\begin{figure}[t]
\centering
\includegraphics[width=\linewidth]{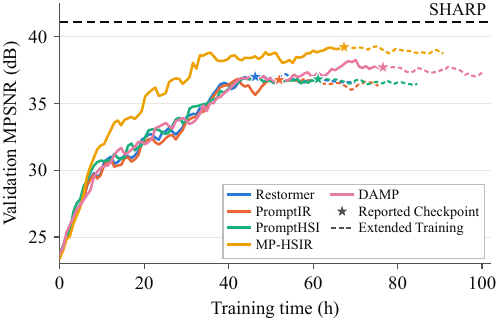}
\vspace{-14pt}
\caption{Validation MPSNR of the compared methods during training. The stars mark the models reported in Table~\ref{table1}, the dashed curves after them show 24 hours of continued training with a lower learning rate, and the horizontal dashed line marks the result of SHARP on the same validation set.}
\label{fig:supp_training}
\vspace{-8pt}
\end{figure}

\noindent\textbf{Training and Extended Training.}
The training settings of the five all-in-one models follow the original papers with necessary adjustments for our data. We evaluate each model on the validation set every hour, and Table~\ref{table1} reports the model when the validation MPSNR saturates. The methods take 46 to 77 hours to reach the reported models, while the construction of SHARP takes about 220 GPU hours in total. To check whether the extra compute explains the gap, we continue training from the reported models for 24 hours with a lower learning rate. As shown in Fig.~\ref{fig:supp_training}, the validation MPSNR of every method improves by at most 0.21\,dB within 24 hours and then declines, and the best compared one, MP-HSIR, remains 1.90\,dB below SHARP. Hence, the compared methods are sufficiently trained, and longer training cannot close the capability gaps, so the advantage of SHARP comes from gap-driven tool construction and planning.

\FloatBarrier
\section{Method Details and Analysis}
\label{sec:supp_method}

This section provides implementation details for \cref{sec:method} and analyzes the accuracy of the decision model and the sensitivity of the results to thresholds.

\subsection{Tool Construction}
\label{sec:supp_construction}

\noindent\textbf{Coding Agent.}
In each round, the coding agent $\Pi$ in \cref{eq:4} reads the current ranking of the coverage gaps $\mathcal{G}$, the Tool Records of the existing tools in the tool pool $\mathcal{K}$, the feedback $\mathcal{F}$ from previous failed attempts, and the diagnostics of capability measurement. It then decides which gap to fill in this round and outputs the network code and training configuration of a new tool. After training, the new tool goes through the staged admission, and the reasons for failure are written back to $\mathcal{F}$ for later attempts. Construction stops when $\Pi$ decides that no further construction is needed, the compute budget is exhausted, or no executable task remains. Throughout construction, $\Pi$ can access only the training and validation sets and has no access to the test sets.

\noindent\textbf{Design Priors.}
The design priors $\mathcal{P}$ exclude all compared methods. When building the final tool pool, $\Pi$ actually referred to the architectures, source code, and pre-trained weights of HSDT~\cite{lai2023hsdt}, PHID~\cite{pan2023phid}, SLDR~\cite{pan2023sldr}, DPHSIR~\cite{lai2022dphsir}, 3DeepRep~\cite{li20263deeprep}, PSGNet~\cite{liu2026psgnet}, HSISR~\cite{li2021hsisr}, SSRT~\cite{fu2024ssrt}, and TFPnP~\cite{wang2023tfpnp}.

\begin{figure}[t]
\centering
\includegraphics[width=\linewidth]{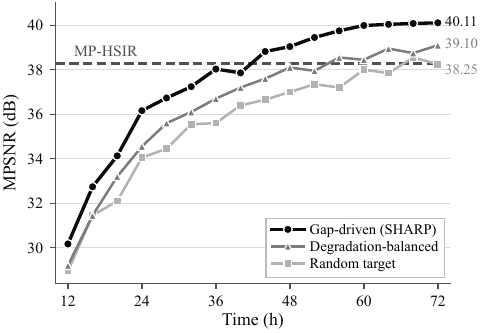}
\vspace{-14pt}
\caption{MPSNR of the three construction strategies over construction time. MPSNR is averaged over the natural scene and remote sensing test sets, and the gap-driven curve is the black line in Fig.~\ref{fig5}. The dashed line marks MP-HSIR.}
\label{fig:supp_strategy}
\vspace{-8pt}
\end{figure}

\noindent\textbf{Construction Strategies.}
To examine the effect of gap-driven construction, we compare three strategies for selecting construction targets under the same 72-hour construction time, namely the gap-driven strategy used by SHARP, a degradation-balanced strategy that distributes construction evenly across degradation types, and random target selection. As shown in Fig.~\ref{fig:supp_strategy}, the gap-driven strategy stays above the other two throughout construction, and at 72\,h it is 1.01\,dB higher than the degradation-balanced strategy and 1.86\,dB higher than random selection. The gap-driven strategy surpasses MP-HSIR at 44\,h, whereas the other two do so only at 56\,h and 68\,h, and random selection falls slightly below MP-HSIR again at 72\,h.

\begin{figure*}[t]
\centering
\includegraphics[width=\textwidth]{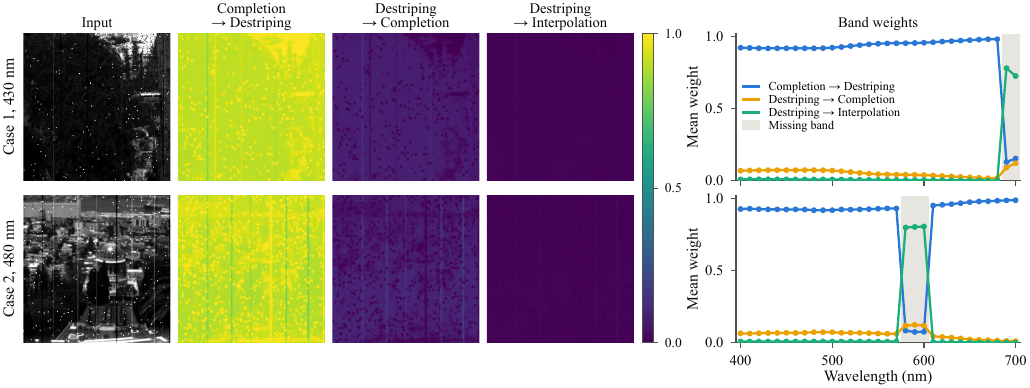}
\vspace{-14pt}
\caption{Fusion weights of a coordinator on two natural scene test samples. The left shows one band of the degraded input and the spatial weights of the three branches on this band. The right shows the mean weight of each band, where the gray regions mark fully missing bands.}
\label{fig:supp_coordinator}
\vspace{-8pt}
\end{figure*}

\noindent\textbf{Coordinator Weights.}
Fig.~\ref{fig:supp_coordinator} shows the fusion weights of a coordinator on two natural scene test samples. Its three branches are all tool chains, namely band completion followed by destriping, destriping followed by band completion, and destriping followed by wavelength-based interpolation. In the band-wise mean weights, the first branch receives 0.92 to 0.99 on the observed bands, while on the fully missing bands the weight shifts to the third branch at 0.73 to 0.81. The weights also vary spatially. On the stripe columns, the weight of the first branch decreases and that of the second branch increases, while on pixels with impulse noise the weight of the first branch increases. Hence, the coordinator selects different tool chains by band and location instead of applying the same chain to the whole image.

\subsection{Shared Decision Model}
\label{sec:supp_decision}

\noindent\textbf{Architecture.}
The encoder $E$ processes all bands in the same way and summarizes the input into a 420-dimensional spatial-spectral statistics vector. For each valid band, $E$ computes 7 statistics, namely the mean, standard deviation, near-zero fraction, horizontal gradient, vertical gradient, change from the neighboring bands, and spectral coordinate. All bands use the same set of statistics, and the differences between bands are reflected by the statistics and spectral coordinates. The band statistics are then aggregated by spectral coordinate into 32 spectral positions, giving a 224-dimensional spectral representation. The spectral coordinate is the normalized physical wavelength when the wavelengths are known and the relative band order otherwise. The spatial part consists of 3 statistic maps, namely the mean, standard deviation, and near-zero fraction, aggregated on an $8\times8$ grid into a 192-dimensional spatial representation. The remaining 4 dimensions are the two endpoints of the spectral range, the valid-band fraction, and the valid-pixel fraction. All statistics are computed only on the valid bands and pixels, so $E$ handles different spatial sizes and band counts.

The 420-dimensional vector is mapped to a 96-dimensional latent representation by a two-layer MLP with a 128-dimensional hidden layer. Each candidate tool has a 16-dimensional tool encoding $v_a$, and an 8-dimensional domain encoding distinguishes natural scenes from remote sensing. The transition network $\phi$ concatenates the current representation $Z_t$, the tool encoding, and the domain encoding into a 120-dimensional vector and outputs a 96-dimensional state change through a 128-dimensional hidden layer. The state change is added to $Z_t$ to obtain the predicted representation after execution $\hat{Z}_{t+1}$, and $\phi$ in \cref{eq:8} denotes the complete transition including this addition.

The quality head $\psi_q$ concatenates the reference representation $Z_0$, the representation to be scored, and the domain encoding into a 200-dimensional input and outputs normalized quality scores of MPSNR, MSSIM, and SAM relative to the reference through a 128-dimensional hidden layer. The model scores the representation $\hat{Z}_{t+1}$ predicted before execution and the actual representation $Z_{t+1}$ after execution, and subtracts the score of $Z_t$ to obtain the quality changes from pre-execution prediction and post-execution assessment, respectively. The risk head $\psi_e$ concatenates the representations before and after execution and the domain encoding into the same 200-dimensional input and outputs the severe-harm probability through a 64-dimensional hidden layer and a sigmoid. The quality and risk heads share the same latent space, so pre-execution prediction and post-execution assessment use the same representations. All hidden layers use GELU activations.

\begin{table}[t]
\centering
\caption{Prediction accuracy of the decision model on the holdout part of the validation set. $\rhoB$ denotes the Spearman correlation between the predicted and measured changes of each metric.}
\vspace{-4pt}
\label{tab:supp_decision}
\footnotesize
\setlength{\tabcolsep}{6pt}
\renewcommand{\arraystretch}{1.15}
\begin{tabular}{lcccc}
\toprule
Stage & $\rhoS{MPSNR}$ & $\rhoS{MSSIM}$ & $\rhoS{SAM}$ & AUROC \\
\midrule
Pre-execution  & 0.88 & 0.80 & 0.91 & 0.82 \\
Post-execution & \best{0.93} & \best{0.87} & \best{0.95} & \best{0.90} \\
\bottomrule
\end{tabular}
\vspace{-8pt}
\end{table}

\noindent\textbf{Prediction Accuracy.}
To check whether the predictions of the decision model are reliable, we evaluate it on the holdout part of the validation set, which takes no part in training, threshold selection, or model selection and contains 160 states, 80 from each domain. Table~\ref{tab:supp_decision} reports the Spearman correlation $\rhoB$ between the predicted and measured quality changes for pre-execution prediction and post-execution assessment, together with the AUROC of the risk head for detecting severe harm. The AUROC is computed over all pairs of states and candidate tools, with the occurrence of severe harm after actual execution as the label and the probability from the risk head as the score. For pre-execution prediction, the correlations with the measured quality changes are 0.80 to 0.91, and the AUROC is 0.82. Post-execution assessment is higher on all metrics, with correlations of 0.87 to 0.95 and an AUROC of 0.90, showing that it uses information from the actual results instead of merely repeating the pre-execution judgment. In addition, the decision model selects the measured best tool in 83.5\% of the states, compared with only 11.4\% for random selection among the same candidates.

\subsection{Threshold Sensitivity}
\label{sec:supp_threshold}

\begin{table}[t]
\centering
\caption{Sensitivity to the inference settings. Only one setting is changed at a time, and the others keep their baseline values.}
\vspace{-4pt}
\label{tab:supp_inference_thr}
\footnotesize
\setlength{\tabcolsep}{1.2pt}
\renewcommand{\arraystretch}{1.1}
\begin{tabular}{ccccccccc}
\toprule
\multirow{2}{*}{Setting} & \multicolumn{4}{c}{Natural Scene} & \multicolumn{4}{c}{Remote Sensing} \\
\cmidrule(lr){2-5}\cmidrule(lr){6-9}
 & MPSNR & MSSIM & SAM & Steps & MPSNR & MSSIM & SAM & Steps \\
\midrule
Baseline & 43.90 & 0.972 & 3.20 & 3.7 & 36.33 & 0.896 & 5.51 & 3.2 \\
\midrule
$\eta_{\mathrm{inf}}=1\%$ & 43.22 & 0.967 & 3.88 & 3.1 & 35.79 & 0.892 & 6.02 & 2.9 \\
$\eta_{\mathrm{inf}}=10\%$ & 43.57 & 0.970 & 3.61 & 3.9 & 36.40 & 0.897 & 5.42 & 3.4 \\
$\xi_{\mathrm{inf}}\times10$ & 43.78 & 0.971 & 3.28 & 3.5 & 36.48 & 0.897 & 5.33 & 3.2 \\
$\xi_{\mathrm{inf}}\times20$ & 43.46 & 0.970 & 3.53 & 3.8 & 36.18 & 0.896 & 5.64 & 3.1 \\
$K_{\mathrm{inf}}=3$ & 42.86 & 0.966 & 4.32 & 2.5 & 35.18 & 0.888 & 6.68 & 2.1 \\
$K_{\mathrm{inf}}=7$ & 43.69 & 0.971 & 3.49 & 4.5 & 36.37 & 0.897 & 5.44 & 3.8 \\
\bottomrule
\end{tabular}
\vspace{-8pt}
\end{table}

\noindent\textbf{Inference Settings.}
We fix the tool pool and the decision model, change one inference setting at a time, and rerun inference on both test sets. We denote the inference counterparts of the admission thresholds with the subscript inf. The risk threshold $\eta_{\mathrm{inf}}$ is the maximum severe-harm probability for a candidate to pass pre-execution screening and is selected on the calibration part of the validation set. The drop tolerance $\xi_{\mathrm{inf}}$ defines a noticeable drop and is 0.05\,dB, 0.0005, and 0.1$^\circ$ for MPSNR, MSSIM, and SAM in the baseline. The step limit $K_{\mathrm{inf}}$ is 5. As shown in Table~\ref{tab:supp_inference_thr}, tightening $\eta_{\mathrm{inf}}$ to 1\% rejects more useful tools, reduces the average number of steps, and lowers MPSNR by 0.68 and 0.54\,dB on the two test sets. Relaxing it to 10\% raises MPSNR by only 0.07\,dB on the remote sensing test set and lowers it by 0.33\,dB on the natural scene test set. Relaxing $\xi_{\mathrm{inf}}$ by 10 times changes MPSNR by at most 0.15\,dB, while relaxing it by 20 times lowers MPSNR on both test sets, since each step can then accept more small drops that accumulate over steps. Reducing $K_{\mathrm{inf}}$ to 3 lowers MPSNR by 1.04 and 1.15\,dB, showing that multi-step planning is necessary, while increasing it to 7 changes MPSNR by at most 0.21\,dB, so 5 steps are sufficient.

\begin{table}[t]
\centering
\caption{Sensitivity to the admission thresholds. Only one threshold is changed at a time, and the others keep their baseline values.}
\vspace{-4pt}
\label{tab:supp_admission_thr}
\footnotesize
\setlength{\tabcolsep}{2.6pt}
\renewcommand{\arraystretch}{1.1}
\begin{tabular}{cccccccc}
\toprule
\multirow{2}{*}{Setting} & \multirow{2}{*}{Tools} & \multicolumn{3}{c}{Natural Scene} & \multicolumn{3}{c}{Remote Sensing} \\
\cmidrule(lr){3-5}\cmidrule(lr){6-8}
 & & MPSNR & MSSIM & SAM & MPSNR & MSSIM & SAM \\
\midrule
Baseline & 138 & 43.90 & 0.972 & 3.20 & 36.33 & 0.896 & 5.51 \\
\midrule
$\epsilon\times10$ & 119 & 43.61 & 0.970 & 3.47 & 35.93 & 0.893 & 5.92 \\
$\epsilon\times20$ & 106 & 43.18 & 0.967 & 3.91 & 35.35 & 0.888 & 6.55 \\
$\theta\times0.5$ & 128 & 43.91 & 0.972 & 3.18 & 36.34 & 0.897 & 5.46 \\
$\theta\times0.1$ & 114 & 43.86 & 0.971 & 3.25 & 36.18 & 0.895 & 5.65 \\
$\eta=3\%$ & 126 & 43.88 & 0.971 & 3.23 & 36.27 & 0.896 & 5.55 \\
$\eta=1\%$ & 112 & 43.78 & 0.971 & 3.35 & 36.08 & 0.895 & 5.78 \\
\bottomrule
\end{tabular}
\vspace{-8pt}
\end{table}

\begin{table*}[t]
\centering
\caption{Examples of request parsing.}
\vspace{-4pt}
\label{tab:supp_parsing}
\footnotesize
\renewcommand{\arraystretch}{1.15}
\newcolumntype{L}[1]{>{\raggedright\arraybackslash}p{#1}}
\begin{tabular}{L{0.40\textwidth}L{0.25\textwidth}L{0.12\textwidth}L{0.13\textwidth}}
\toprule
Request & Restoration target & Preference type & Resource budget \\
\midrule
Please remove the noise and stripes in this hyperspectral image while preserving the spectral shape for subsequent unmixing, with no extra limit on runtime or memory. & Gaussian--Poisson noise, additive stripes & Spectral fidelity & None \\
\midrule
Please repair the noise, stripes, and missing pixels as fast as possible, with a total restoration time of at most 60 seconds. & Gaussian--Poisson noise, additive stripes, missing pixels & Runtime & Runtime 60\,s \\
\midrule
Please repair the noise and missing bands with low memory usage, with a peak GPU memory of at most 1536\,MiB. & Gaussian--Poisson noise, missing bands & Memory & Peak memory 1536\,MiB \\
\bottomrule
\end{tabular}
\vspace{-8pt}
\end{table*}

\noindent\textbf{Admission Thresholds.}
Since rebuilding the tool pool is costly, we reuse the per-tool admission measurements from construction, re-judge whether each tool passes under stricter $\epsilon$, $\theta$, and $\eta$, and mask the tools that fail during inference while keeping the decision model unchanged. As shown in Table~\ref{tab:supp_admission_thr}, tightening $\theta$ and $\eta$ removes 10 to 26 tools but changes MPSNR by at most 0.12\,dB on the natural scene test set and 0.25\,dB on the remote sensing test set, so the results are insensitive to these two thresholds. This is because most tools in both domains have a severe-harm rate of 0, so these two thresholds remove only the few tools with severe-harm risk, which are likely selected rarely during inference or have functionally similar substitutes. Tightening $\epsilon$ has a larger effect. At $\epsilon\times20$, 32 tools are removed and MPSNR drops by 0.72 and 0.98\,dB, since a stricter $\epsilon$ also discards tools with small but useful gains. Under all settings, SHARP remains above all compared methods in MPSNR. This analysis reflects only the sensitivity of the screening step to the thresholds and does not account for the different tools that $\Pi$ might build under other thresholds.

\subsection{User Requirements}
\label{sec:supp_user}

\begin{table*}[t]
\centering
\caption{Full results on groups A, B, and C of the natural scene and remote sensing test sets. The best and second-best results are in \textbf{bold} and \underline{underlined}, and Input denotes the degraded input, which is excluded from the ranking. $^{*}$ denotes RGB restoration agents equipped with HSI tools.}
\vspace{-4pt}
\label{tab:supp_full}
\footnotesize
\setlength{\tabcolsep}{5pt}
\renewcommand{\arraystretch}{1.0}
\begin{tabular}{llccccccccc}
\toprule
 & \multirow{2}{*}{Method} & \multicolumn{3}{c}{Group A} & \multicolumn{3}{c}{Group B} & \multicolumn{3}{c}{Group C} \\
\cmidrule(lr){3-5}\cmidrule(lr){6-8}\cmidrule(lr){9-11}
 & & MPSNR$\uparrow$ & MSSIM$\uparrow$ & SAM$\downarrow$ & MPSNR$\uparrow$ & MSSIM$\uparrow$ & SAM$\downarrow$ & MPSNR$\uparrow$ & MSSIM$\uparrow$ & SAM$\downarrow$ \\
\midrule
\multirow{10}{*}{\rotatebox{90}{Natural Scene}}
 & Input & 22.53 & 0.446 & 28.90 & 22.28 & 0.466 & 29.61 & 22.04 & 0.481 & 28.15 \\
\cmidrule(l){2-11}
 & Restormer & 39.37 & 0.945 & 4.89 & 40.05 & 0.953 & 4.82 & 39.44 & 0.944 & 5.01 \\
 & PromptIR & 39.04 & 0.941 & 5.08 & 39.63 & 0.950 & 5.10 & 39.29 & 0.943 & 5.30 \\
 & PromptHSI & 37.41 & 0.925 & 6.03 & 37.38 & 0.924 & 6.55 & 37.17 & 0.919 & 6.93 \\
 & MP-HSIR & \second{41.69} & \second{0.956} & \second{4.22} & \second{43.04} & \second{0.967} & \second{3.96} & \second{41.86} & \second{0.960} & \second{4.06} \\
 & DAMP & 39.41 & 0.940 & 5.12 & 39.99 & 0.949 & 5.34 & 39.56 & 0.943 & 5.69 \\
 & AgenticIR$^{*}$ & 35.83 & 0.908 & 6.88 & 36.52 & 0.911 & 6.61 & 35.91 & 0.908 & 6.85 \\
 & 4KAgent$^{*}$ & 35.58 & 0.903 & 7.00 & 36.25 & 0.905 & 6.74 & 35.83 & 0.903 & 6.90 \\
 & TIR-Agent$^{*}$ & 36.18 & 0.914 & 6.54 & 36.97 & 0.917 & 6.22 & 36.31 & 0.915 & 6.48 \\
\cmidrule(l){2-11}
 & SHARP & \best{43.38} & \best{0.966} & \best{3.16} & \best{45.23} & \best{0.979} & \best{3.02} & \best{43.07} & \best{0.970} & \best{3.42} \\
\midrule
\multirow{10}{*}{\rotatebox{90}{Remote Sensing}}
 & Input & 24.92 & 0.489 & 20.23 & 24.65 & 0.499 & 26.15 & 24.41 & 0.443 & 28.64 \\
\cmidrule(l){2-11}
 & Restormer & 32.30 & 0.780 & 7.59 & 32.63 & 0.813 & 7.70 & 31.22 & 0.756 & 7.99 \\
 & PromptIR & 32.18 & 0.777 & 7.56 & 32.60 & 0.810 & 7.66 & 31.23 & 0.750 & 8.04 \\
 & PromptHSI & \second{34.65} & \second{0.881} & \second{5.31} & 34.91 & \second{0.901} & \best{5.46} & \second{33.41} & \second{0.846} & \best{5.93} \\
 & MP-HSIR & 34.57 & 0.852 & 5.59 & \second{35.35} & 0.886 & \second{5.72} & 33.17 & 0.829 & 6.33 \\
 & DAMP & 32.95 & 0.812 & 6.44 & 33.33 & 0.841 & 6.55 & 31.98 & 0.784 & 7.00 \\
 & AgenticIR$^{*}$ & 31.28 & 0.746 & 7.61 & 31.64 & 0.748 & 7.47 & 30.18 & 0.742 & 8.05 \\
 & 4KAgent$^{*}$ & 30.91 & 0.733 & 7.75 & 31.32 & 0.735 & 7.59 & 29.85 & 0.729 & 8.18 \\
 & TIR-Agent$^{*}$ & 31.50 & 0.760 & 7.46 & 31.74 & 0.761 & 7.36 & 30.41 & 0.755 & 7.89 \\
\cmidrule(l){2-11}
 & SHARP & \best{36.82} & \best{0.900} & \best{4.53} & \best{37.28} & \best{0.915} & 5.92 & \best{34.88} & \best{0.874} & \second{6.09} \\
\bottomrule
\end{tabular}
\vspace{-8pt}
\end{table*}

\noindent\textbf{Request Parsing.}
We use Qwen2.5-1.5B-Instruct~\cite{yang2024qwen25} to parse the text request $U$ into the restoration target, preference type, and resource budget used for planning. Table~\ref{tab:supp_parsing} gives three examples.

\FloatBarrier
\section{Additional Results}
\label{sec:supp_results}

\noindent\textbf{Full Results on the Main Test Sets.}
Table~\ref{table1} reports only the MPSNR of each group, and Table~\ref{tab:supp_full} gives all three metrics on groups A, B, and C of both test sets. SHARP achieves the highest MPSNR and MSSIM in every group and the lowest SAM in four of the six groups.

\begin{figure*}[!tp]
\centering
\includegraphics[width=0.92\textwidth]{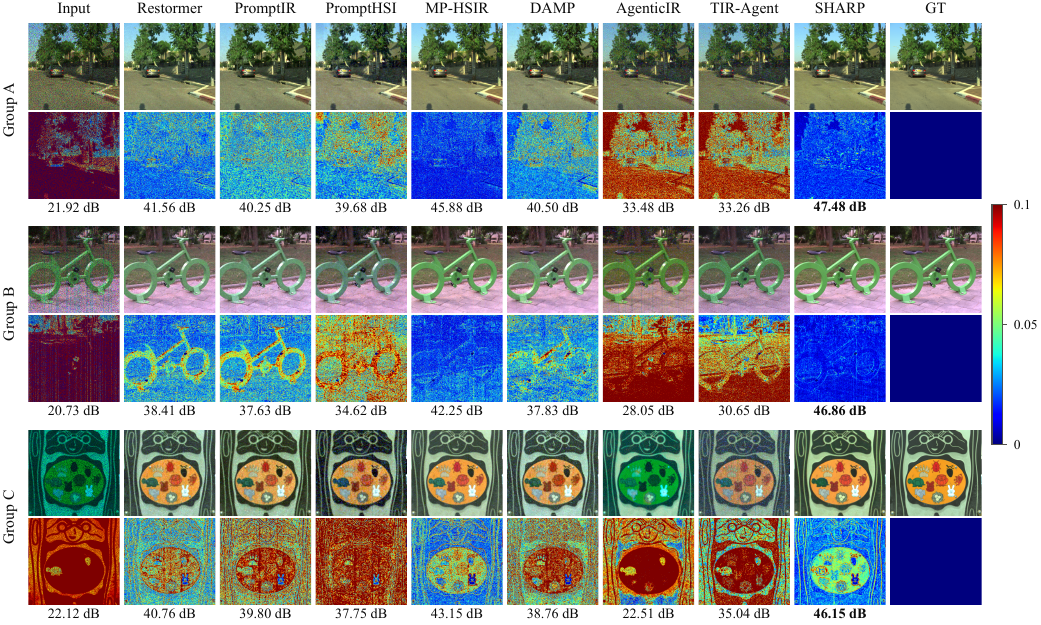}
\vspace{-14pt}
\caption{Visual comparison on groups A, B, and C of the natural scene test set. The sample of group A contains impulse noise and missing pixels. The sample of group B contains multiplicative stripes, dead lines, impulse noise, missing pixels, and missing bands. The sample of group C contains blur, dead lines, impulse noise, missing pixels, and missing bands. For each sample, the upper row shows the pseudo-color images, and the lower row shows their residuals to the GT.}
\label{fig:supp_visual_natural}
\vspace{-8pt}
\end{figure*}

\begin{figure*}[!tp]
\centering
\includegraphics[width=0.92\textwidth]{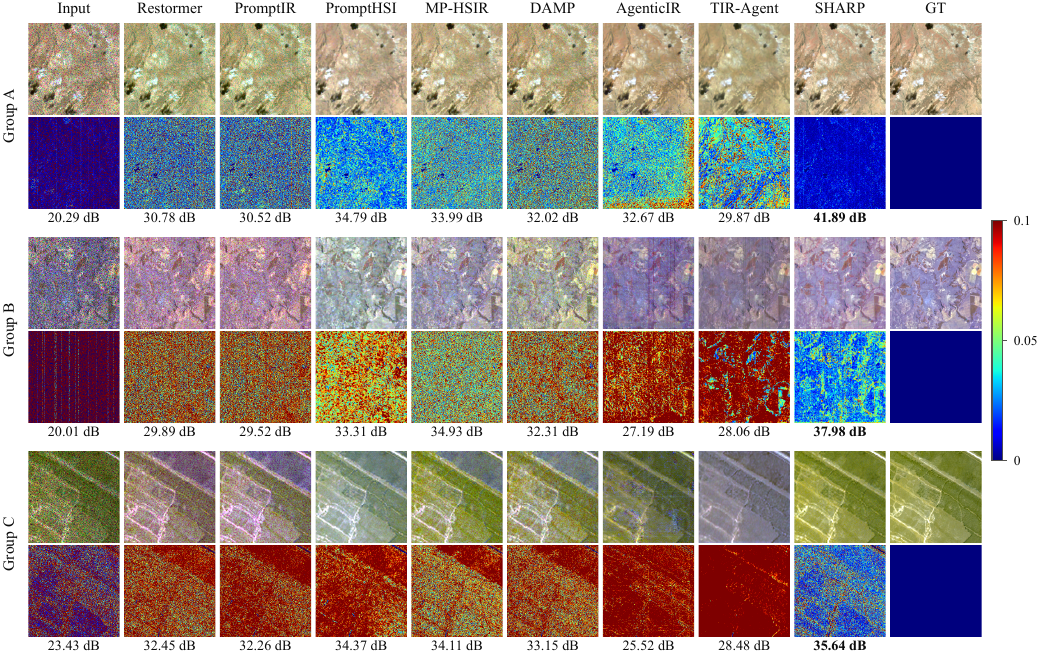}
\vspace{-14pt}
\caption{Visual comparison on groups A, B, and C of the remote sensing test set. The sample of group A is from EnMAP and contains blur, multiplicative stripes, dead lines, impulse noise, and missing pixels. The sample of group B is from EMIT and contains multiplicative stripes, dead lines, impulse noise, missing pixels, and missing bands. The sample of group C is from AVIRIS-NG and contains downsampling, missing pixels, and missing bands.}
\label{fig:supp_visual_remote}
\vspace{-8pt}
\end{figure*}

\noindent\textbf{Visual Comparison on the Main Test Sets.}
Figs.~\ref{fig:supp_visual_natural} and~\ref{fig:supp_visual_remote} show the restoration results of one sample from each of groups A, B, and C on the natural scene and remote sensing test sets. The pseudo-color images use the three bands closest to 650, 550, and 450\,nm, and all methods share the same display range. Under compound degradations, most compared methods produce clearly flawed results, and the main problems are remaining degradations and color shifts. The former appears as residual noise and stripes, and the latter is especially severe on the remote sensing samples. For example, TIR-Agent almost loses the original green in remote sensing group C. Both problems appear as large high-error regions in the residual maps. SHARP achieves the highest MPSNR on all 6 samples, largely removes noise and stripes, and gives the colors closest to the GT.

\begin{figure*}[!tp]
\centering
\includegraphics[width=\textwidth]{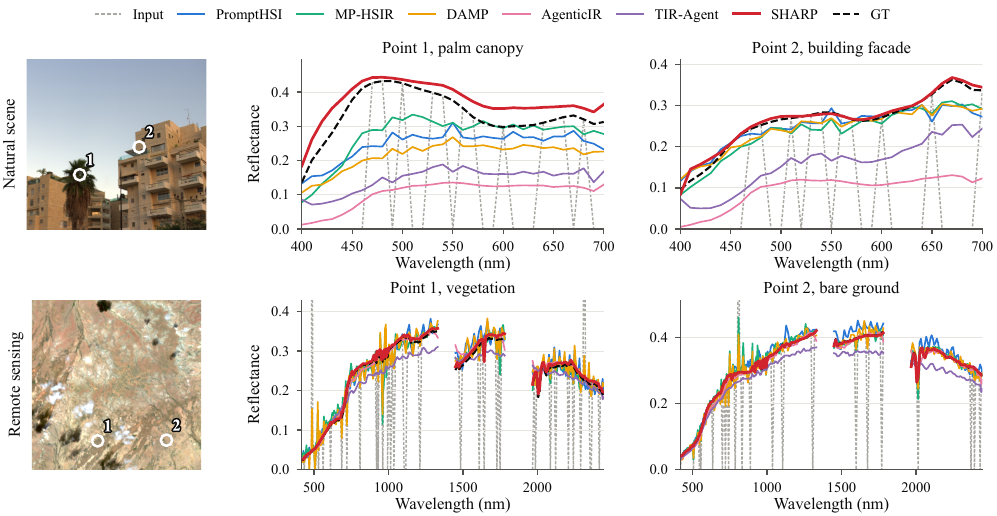}
\vspace{-14pt}
\caption{Spectral curves of two pixels in each of the natural scene and remote sensing images. The circles in the left images mark the pixel locations. The gaps in the remote sensing curves are atmospheric absorption bands.}
\label{fig:supp_spectra}
\vspace{-8pt}
\end{figure*}

\noindent\textbf{Spectral Curves.}
Fig.~\ref{fig:supp_spectra} compares the spectra of two pixels in each domain. The points of the input curves that drop to 0 or rise to 1 come from missing pixels, missing bands, and impulse noise. In the natural scene, the palm canopy spectra restored by the compared methods are all clearly below the GT and relatively flat, missing the peak of the GT near 480\,nm and its decline after 550\,nm. SHARP restores a curve shape consistent with the GT. For the building facade, the curve of SHARP nearly coincides with the GT, PromptHSI, MP-HSIR, and DAMP fall below the GT after 650\,nm, and the reflectance of AgenticIR and TIR-Agent is low overall. On the remote sensing image, the curves of SHARP nearly coincide with the GT in all three spectral segments, whereas PromptHSI and DAMP oscillate clearly near 1000\,nm and in the shortwave infrared, and the reflectance of TIR-Agent is low overall.

\begin{figure*}[!tp]
\centering
\includegraphics[width=\textwidth]{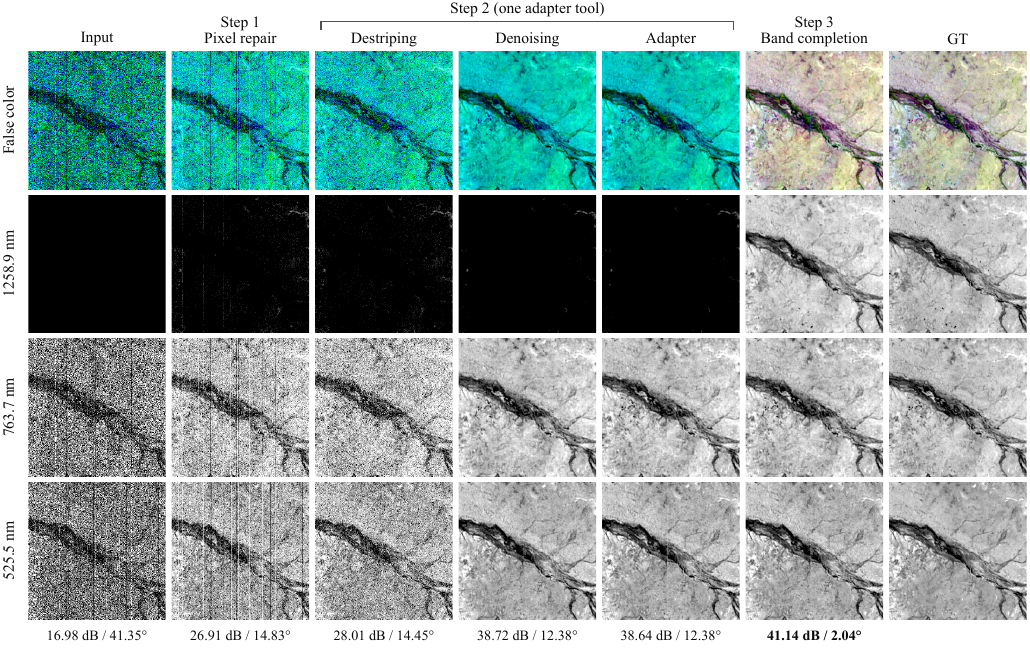}
\vspace{-14pt}
\caption{Step-by-step results of SHARP on a remote sensing sample. The first row shows the pseudo-color images, and the other three rows show its three display bands at 1258.9, 763.7, and 525.5\,nm, where 1258.9\,nm is entirely missing in the input. The MPSNR and SAM over the full spectrum are given at the bottom.}
\label{fig:supp_trajectory}
\vspace{-8pt}
\end{figure*}

\begin{figure*}[!tp]
\centering
\includegraphics[width=\textwidth]{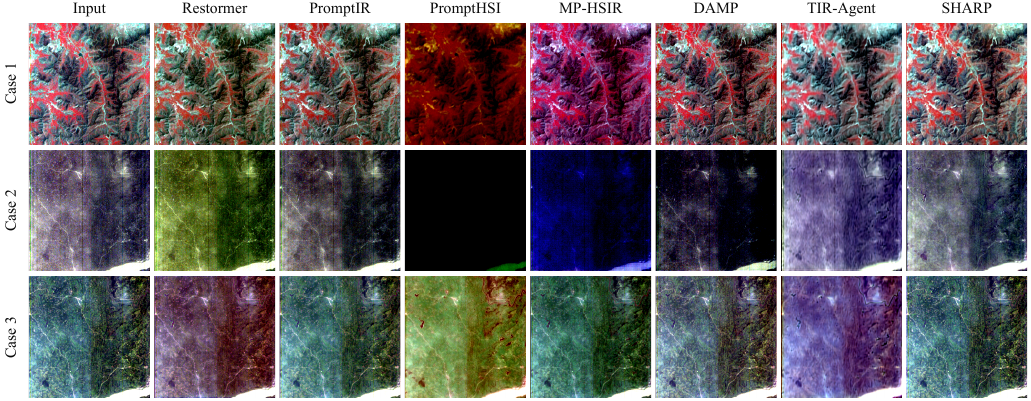}
\vspace{-14pt}
\caption{Results of each method on three real Hyperion regions.}
\label{fig:supp_hyperion}
\vspace{-8pt}
\end{figure*}

\noindent\textbf{Step-by-Step Execution.}
Fig.~\ref{fig:supp_trajectory} shows the complete process of SHARP on a remote sensing sample from group B. The sample is from EnMAP and contains additive stripes, Gaussian--Poisson noise, missing pixels, and missing bands. SHARP makes 10 attempts and accepts 3 steps. The first step repairs missing pixels and raises the MPSNR from 16.98\,dB to 26.91\,dB. The second step executes an adapter tool, and the figure expands its three internal stages of destriping, denoising, and adapter correction, which belong to the same step. Denoising brings most of the gain of this step, and the adapter makes only a small correction. The third step completes the missing bands, reducing the SAM from 12.38$^\circ$ to 2.04$^\circ$ and raising the MPSNR to 41.14\,dB. The single-band images show that 1258.9\,nm remains nearly empty after the first two steps, which makes the pseudo-color images cyan, until it is recovered in the third step. The other 7 attempts are all rejected by the post-execution assessment. Six of them barely change the image, and the remaining one would decrease the MPSNR by 0.15\,dB and increase the SAM by 0.23$^\circ$ when measured, which the post-execution assessment also predicts as a quality decrease. All 6 attempts after the third step are rejected, the number of attempts reaches the limit of 10, and SHARP outputs the last accepted result.

\noindent\textbf{Real Hyperion Data.}
The tool pool is constructed on simulated degradations and cannot cover all real compound degradations. Fig.~\ref{fig:supp_hyperion} shows three failure cases on EO-1 Hyperion data. These data come from a sensor unseen in training, contain real stripes, dead lines, noise, haze, and missing bands, and have no clean reference. On these cases, several compared methods severely mis-restore the images. For example, the output of PromptHSI in case 2 is almost black, and that of MP-HSIR is bluish overall. These methods do not judge at each step whether the result degrades the image and roll back accordingly, so incorrect restoration results directly become the output. The post-execution assessment of SHARP rejects results predicted to decrease quality, so its outputs keep the tone of the inputs and at least avoid further degradation of image quality.

\end{document}